\documentclass[journal]{IEEEtran}
\usepackage{amsmath,amssymb,amsfonts}
\usepackage{cases}
\usepackage{color,xcolor}
\usepackage{graphicx}
\usepackage{subfigure}
\usepackage{capt-of}
\usepackage{algorithm}
\usepackage{algorithmic}
\usepackage{epstopdf}
\usepackage{multirow}
\usepackage{rotating}
\usepackage{booktabs}
\usepackage{tikz}
\usepackage{acronym}
\usepackage{newtxmath}
\usepackage{amsmath}
\usepackage{empheq}
\usepackage{epstopdf}
\usepackage{float}
\usepackage{booktabs}
\usepackage{tabularx}
\usepackage{multirow}
\usepackage{array}
\usepackage[table]{xcolor}
\usepackage{pifont}

\usepackage[demo,
            export]{adjustbox}  
\usepackage{tabularray}
\usepackage{colortbl}
\usepackage[colorlinks,
linkcolor=blue,
anchorcolor=blue,
citecolor=blue
]{hyperref}
\usepackage{amssymb}
\usepackage{array} 
\usepackage{catchfilebetweentags}
\definecolor{tableTitleColor}{rgb}{0.8,0.8,0.8}
\begin{document}

\title{Deep Newton Unfolding Guided Low-Rank Representation for Subspace Clustering}

\author{Hui Chen, Rui Yu, Xinjie Wang, Xianchao Xiu, and Wanquan Liu, \IEEEmembership{Senior Member,~IEEE}

\thanks{This work was supported in part by the National Natural Science Foundation of China (Nos. 52575630, 12371306) and the Shenzhen Nature Science Research Foundation Key Project (No. ZDYJ20251211121303005). (\textit{Corresponding author: Xianchao Xiu}.)}
\thanks{H. Chen, R. Yu and X. Wang are with the School of Automation Engineering, Shanghai University of Electric Power, Shanghai 200090, China (e-mail: chenhui@shiep.edu.cn; 2585229402@mail.shiep.edu.cn; 1840403867@mail.shiep.edu.cn).}
\thanks{X. Xiu is with the School of Mechatronic Engineering and Automation,  Shanghai University,  Shanghai 200444, China (e-mail: xcxiu@shu.edu.cn).}
\thanks{W. Liu is with the School of Intelligent Systems Engineering, Sun Yat-sen University, Guangzhou 510275, China (e-mail: liuwq63@mail.sysu.edu.cn).}
}

\maketitle

\begin{abstract}
Low-rank representation (LRR) has been widely recognized as a powerful tool for image processing and machine learning tasks. Nevertheless, conventional LRR solvers suffer from tedious manual parameter tuning and enormous iterative optimization, while existing data-driven LRR networks are predominantly deep unfolding architectures guided by first-order methods. To address these limitations, this paper develops two efficient semismooth Newton-based deep unfolding networks for solving LRR. Technically, we first derive an efficient semismooth Newton algorithm within the augmented Lagrangian framework, which is subsequently unfolded into an end-to-end trainable deep network, dubbed LRRDNN, to enable automatic parameter learning. On this basis, we further present an enhanced variant called LRRDNN+, where iterative Newton-direction solvers with proximal mappings are replaced by lightweight learnable modules. Extensive experiments demonstrate that the proposed LRRDNN and LRRDNN+ achieve competitive performance in subspace clustering. The source code is publicly available at \url{https://github.com/xianchaoxiu/LRRDNN}.
\end{abstract}

\begin{IEEEkeywords}
Low-rank representation, semismooth Newton method, deep unfolding networks, subspace clustering
\end{IEEEkeywords}

\section{Introduction}
\IEEEPARstart{H}{igh-dimensional} data are widely encountered in computer vision, pattern recognition, and data analysis \cite{ray2021various}. Although such data may have very high ambient dimensions, their intrinsic structures often reside in a union of low-dimensional subspaces \cite{wright2022high,miao2025comprehensive}. Thus, subspace clustering is proposed to identify these latent subspaces and partition samples according to their underlying memberships \cite{chen2023fuzzy,cai2022efficient}. Due to its ability to uncover structural relationships without label information, it has been broadly investigated in fields such as image processing, video analysis, motion segmentation, and fault diagnosis 
\cite{sun2022tensor,zhou2023consistency,wang2024multiscale,fei2025deep}.

Generally speaking, existing subspace clustering methods can be summarized into three categories, i.e., sparse representation-based, low-rank representation (LRR)-based, and deep learning-based. Specifically, sparse representation-based methods characterize relationships among samples through the self-expressiveness property, assuming that each sample can be reconstructed as a linear combination of a small number of other samples. For example, sparse subspace clustering (SSC) \cite{elhamifar2013sparse} employs an $\ell_1$-norm constraint to obtain sparse representations, least-squares regression (LSR) \cite{lu2012robust} provides an efficient alternative through collaborative representation. Furthermore, leveraging the advantages of the $\ell_{2,1}$-norm or $\ell_{2,0}$-norm \cite{tian2022comprehensive} in terms of efficiency and robustness, structured sparse representation-based methods have been proposed; see structured sparse relation representation (SSRR) \cite{wei2022structured}, evolutionary dynamic sparse subspace clustering (EDSSC) \cite{sui2020dynamic}, and joint sparse subspace clustering (JSSC) \cite{zhu2025joint} for example.  

\begin{figure*}[t]
\includegraphics[width=1\textwidth]{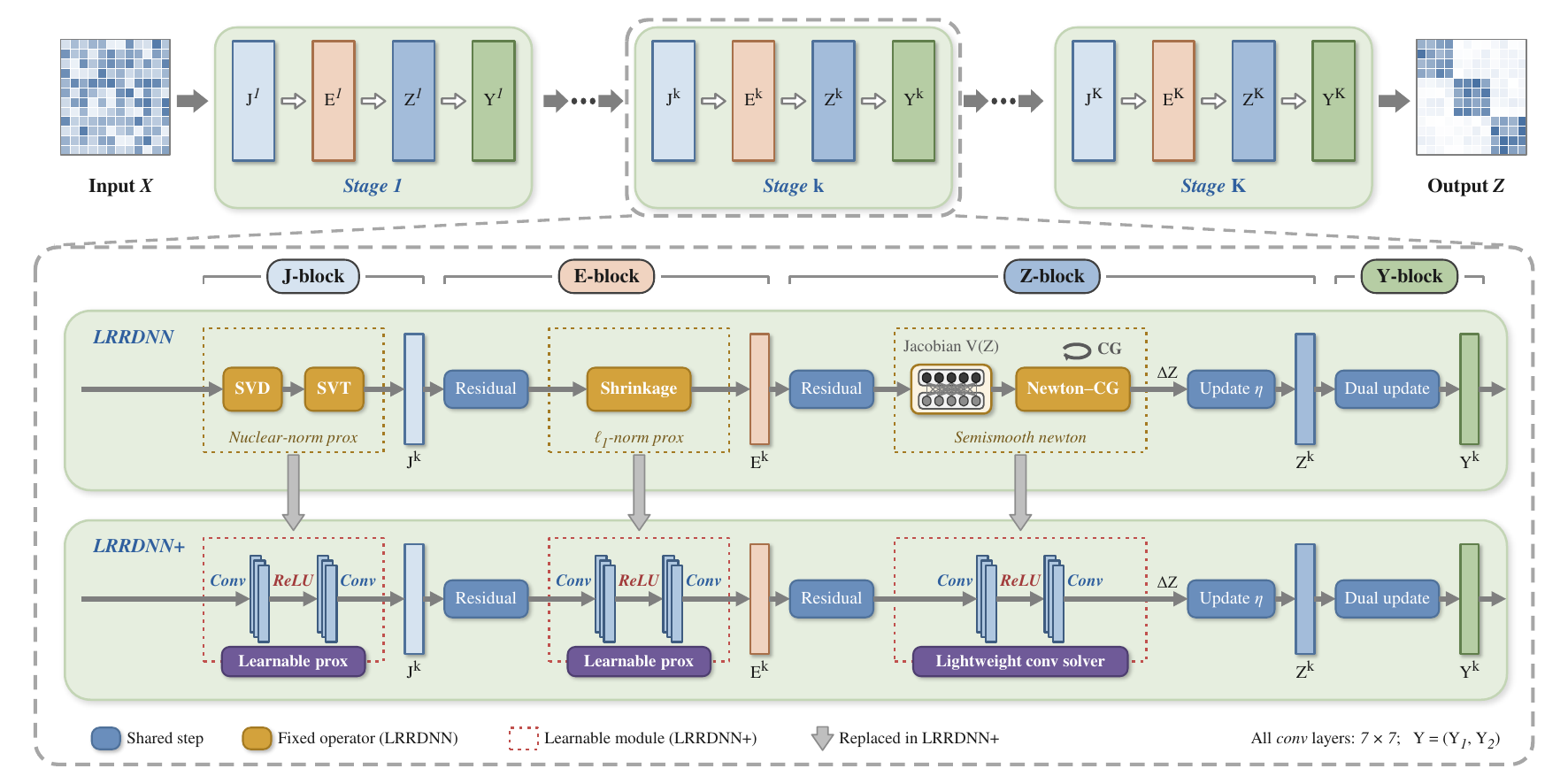}
\vspace{-0.5cm}
    \caption{Overview of the proposed LRRDNN and LRRDNN+.}
    \label{framework_LRRDNN}
\end{figure*}

LRR-based methods have attracted considerable attention in subspace clustering. In fact, LRR aims to learn a low-rank self-representation matrix to capture global correlations between data samples \cite{liu2013robust}. The classical LRR formulation employs the nuclear norm as a convex surrogate for the matrix rank, with singular value thresholding providing an effective solution to the associated optimization subproblem \cite{cai2010singular}. However, this formulation often requires repeated singular value decompositions (SVD), and the nuclear norm may not fully capture complex rank structures. In this regard, several extensions of LRR have been developed to improve its representation capability. Specifically, latent LRR introduces latent variables to capture unobserved components in the data \cite{liu2011latent}. Tensor-based methods exploit higher-order correlations between samples, including tensor LRR (TLRR) \cite{zhou2021tensor}, enhanced tensor LRR (ETLRR)  \cite{du2022enhanced}, and bilateral tensor LRR (BTLRR) \cite{ding2025bilateral}. Other rank-related formulations include the truncated Frobenius-norm minimization for latent LRR (TFLLRR) \cite{liu2025efficient} and latent LRR with a transformed Schatten-1 penalty (TS1-LLRR) \cite{hu2024subspace}.  Furthermore, learning idempotent representation (IDR) \cite{wei2023learning} and interpretable subspace clustering (ISC) \cite{zhang2026interpretable} incorporate idempotent representation structures and interpretable representation structures, respectively. Although these methods can improve low-rank modeling from different perspectives, their optimization generally involves iterative updates of variables and requires manual selection of regularization parameters. This dependence can make their performance sensitive to optimization procedures and parameter settings, limiting their adaptability across different datasets. 

Deep learning-based methods have been increasingly explored for subspace clustering, as neural networks can learn nonlinear representations from high-dimensional data \cite{lv2021pseudo,zhang2021selfexpressive,ren2024deep}. A common architecture combines an autoencoder with a self-expressive layer, where the encoder maps input samples into a latent space and the self-expressive layer learns a coefficient matrix to characterize relationships among latent features \cite{peng2022adaptive,zhu2024multiview}. Recently, cross-layer self-representation enhanced deep subspace clustering with self-supervision \cite{peng2024crosslayer}, tensor self-representation networks optimized via the alternating direction method of multipliers \cite{chen2025tensor}, and deep subspace clustering under class relation constraint \cite{zhao2025classrelation} have achieved excellent clustering performance by incorporating prior information. Although these deep subspace clustering methods have adopted optimization strategies tailored to their respective network architectures and learning objectives, with some incorporating low-rank constraints or explicit optimization schemes, a significant challenge remains: \textit{how to develop a trainable network that can incorporate second-order information and facilitate data-adaptive parameter learning in the LRR framework.}

Motivated by these challenges, we develop two LRR-based deep Newton unfolding frameworks for subspace clustering, termed LRRDNN and LRRDNN+, as shown in Fig. \ref{framework_LRRDNN}. Unlike the existing LRR-based networks, we first leverage the properties of the objective function to design an alternating direction method of multipliers (ADMM)-based algorithm that incorporates the semismooth Newton technique, and then unfold this algorithm into end-to-end trainable deep networks, enabling the adaptive learning of both parameters and structures. The main contributions of this paper can be summarized in the following three aspects.

\begin{itemize}
    \item To the best of our knowledge, LRRDNN is the first attempt that integrates the semismooth Newton method into the unfolding framework to exploit generalized second-order information for self-representation learning.
    \item An enhanced variant called LRRDNN+ is developed by replacing predefined proximal mappings and iterative Newton-direction computation with lightweight learnable convolutional modules, improving the flexibility and efficiency of the network.
    \item Extensive experiments in subspace clustering comparisons, noise robustness tests, ablation studies, and computational efficiency analyses  demonstrate the effectiveness of the proposed methods. The results reveal that our LRRDNN+ achieves desirable clustering performance in a single stage, while requiring less processing time and fewer parameters.
\end{itemize}

The structure of this paper is outlined as follows. Section
\ref{preliminaries} introduces notations and related works. Section \ref{The Proposed Method} presents the proposed model and related optimization algorithm. Section \ref{Numerical Studies} shows the numerical results and ablation experiments. Section \ref{Conclusion} concludes this paper.

\section{Preliminaries}\label{preliminaries}
This section first introduces some notations, then reviews
deep unfolding networks and the semismooth Newton method.

\subsection{Notations}
Throughout this paper, matrices are denoted by boldface uppercase
letters, vectors by boldface lowercase letters, and scalars by
italic letters. Let $\mathbb{R}^{m\times n}$ denote the space of
$m\times n$ real matrices. For a matrix
$\mathbf{X}\in\mathbb{R}^{m\times n}$, $x_{ij}$ denotes its
$(i,j)$-th element, and $\mathbf{X}^{\top}$ denotes its transpose.
The Frobenius norm and the element-wise $\ell_1$-norm of
$\mathbf{X}$ are defined as
$\|\mathbf{X}\|_{F}=
(\sum_{i=1}^{m}\sum_{j=1}^{n}x_{ij}^{2})^{1/2}$
and
$\|\mathbf{X}\|_{1}=\sum_{i=1}^{m}\sum_{j=1}^{n}|x_{ij}|$,
respectively. Let $\sigma_i(\mathbf{X})$ denote the
$i$-th singular value of $\mathbf{X}$, and the nuclear norm  is defined as
$\|\mathbf{X}\|_{*}=\sum_{i=1}^{r}\sigma_i(\mathbf{X})$,
where $r=\operatorname{rank}(\mathbf{X})$. For two matrices
$\mathbf{A}$ and $\mathbf{B}$ of the same size, their Frobenius
inner product is defined as
$\langle\mathbf{A},\mathbf{B}\rangle=
\operatorname{Tr}(\mathbf{A}^{\top}\mathbf{B})$,
where $\operatorname{Tr}(\cdot)$ denotes the matrix trace.
Furthermore, $\mathbf{I}$ denotes an identity matrix of
appropriate size. Other notation will be introduced when it
first appears.

\subsection{Deep Unfolding Networks}
Deep unfolding, also known as algorithm unfolding, embeds
traditional iterative optimization algorithms in deep neural
networks by mapping their iterative updates into a sequence
of trainable stages \cite{monga2021algorithm}. This strategy combines the interpretability of model-based optimization with the learning capability of
deep neural networks \cite{shlezinger2023model}. Deep unfolding has witnessed widespread use in image compressive
sensing \cite{bertocchi2020deep,song2023dynamic}, tensor completion \cite{mai2022deepunrolled,mai2024attention}, and magnetic resonance
imaging  \cite{luo2024joint,shen2026unfolding}. These methods demonstrate
the capability of deep unfolding in addressing complex problems, which motivates this paper to adopt this strategy to solve the LRR problem.

\subsection{Semismooth Newton Method}
The semismooth Newton (SSN) method is an extension of the classical Newton method  \cite{qi1993nonsmooth} and has found extensive applications in nonsmooth optimization problems, including semidefinite programming \cite{zhao2010newtoncg}, generic convex optimization \cite{ali2017semismooth}, and Lasso optimization \cite{li2018ssnal}. Recent studies have also incorporated SSN into deep unfolding networks, such as DeepSN-Net for blind image restoration \cite{deng2025deepsn} and SNUM-Net for multi-modal image super-resolution \cite{zhang2025snum}. In summary, by combining generalized Jacobian information with efficient iterative solvers for linear systems, the SSN method provides a versatile Newton-type framework for nonsmooth optimization. Unlike the above \cite{deng2025deepsn, zhang2025snum}, which employ a U-Net architecture to design SSN, this paper explores lightweight convolutional modules to reduce the number of model parameters.

\section{The Proposed Method}\label{The Proposed Method}
This section presents the mathematical formulations and optimization procedures of our LRRDNN and LRRDNN+.

\subsection{Basics of LRR}
Let $\mathbf{X}=[\mathbf{x}_1,\mathbf{x}_2,\ldots,\mathbf{x}_n]
\in\mathbb{R}^{d\times n}$, where $d$ and $n$ denote the feature
dimension and the number of samples, respectively, and each
column $\mathbf{x}_i\in\mathbb{R}^{d}$ represents a data sample.
The self-representation relation is described by
\begin{equation}
\mathbf{X}=\mathbf{X}\mathbf{Z}+\mathbf{E},
\end{equation}
where $\mathbf{Z}\in\mathbb{R}^{n\times n}$ is the
self-representation coefficient matrix that characterizes the
relationships among samples, and
$\mathbf{E}\in\mathbb{R}^{d\times n}$ is the error matrix
that accounts for noise, outliers, or data corruptions.
To reveal the underlying low-dimensional subspace structure,
LRR imposes a low-rank constraint on $\mathbf{Z}$ while
encouraging sparsity in $\mathbf{E}$. The classical LRR model
is formulated as
\begin{equation}
\begin{array}{ll}  
\displaystyle\min_{\mathbf{Z},\mathbf{E}}
& \|\mathbf{Z}\|_{*}+\lambda\|\mathbf{E}\|_{1}\\
\mathrm{s.t.}
& \mathbf{X}=\mathbf{X}\mathbf{Z}+\mathbf{E},
\end{array}
\label{eq:lrr}
\end{equation}
where $\lambda>0$ is the trade-off parameter, $\|\mathbf{Z}\|_{*}$ is the nuclear norm of $\mathbf{Z}$ to promote low-rank structures, and
$\|\mathbf{E}\|_{1}$ is the $\ell_1$-norm
of $\mathbf{E}$ to encourage sparsity. Next, we will attempt to integrate the SNN method in the deep unfolding framework and extend it to scenarios involving learnable priors.

\subsection{LRRDNN}

According to the ADMM, an auxiliary variable $\mathbf{J}\in\mathbb{R}^{n\times n}$ can be  introduced to decouple the low-rank regularization from the reconstruction term. Then problem \eqref{eq:lrr} is equivalently reformulated as
\begin{equation}
\begin{array}{ll}
\displaystyle \min_{\mathbf{J},\mathbf{E},\mathbf{Z}} & \|\mathbf{J}\|_{*}+\lambda\|\mathbf{E}\|_{1} \\ 
\mathrm{s.t.} & \mathbf{X}=\mathbf{XZ}+\mathbf{E}, \mathbf{Z}=\mathbf{J}.
\end{array}
\label{eq:13}
\end{equation}

The corresponding augmented Lagrangian function is
\begin{equation}
\begin{aligned}
&\displaystyle\mathcal{L}(\mathbf{J},\mathbf{E},\mathbf{Z},\mathbf{Y}_1,\mathbf{Y}_2)
=\|\mathbf{J}\|_{*}+\lambda\|\mathbf{E}\|_{1}
+\langle\mathbf{Y}_1,\mathbf{Z}-\mathbf{J}\rangle \\
&+\frac{\beta}{2}\|\mathbf{Z}-\mathbf{J}\|_{F}^{2}
+\langle \mathbf{Y}_2, \mathbf{X}-\mathbf{XZ}-\mathbf{E}\rangle +\frac{\beta}{2}\|\mathbf{X}-\mathbf{XZ}-\mathbf{E}\|_{F}^{2},
\end{aligned}
\label{eq:14}
\end{equation}
where $\mathbf{Y}_1$ and $\mathbf{Y}_2$ are the Lagrange multipliers, and $\beta>0$ is the penalty parameter. Now, it can be decomposed as 
\setcounter{equation}{4}
\begin{subequations}\label{eq:admm_update}
\begin{empheq}[left=\empheqlbrace]{align}
(\mathbf{J,E,Z})
&= \underset{\mathbf{J},\mathbf{E},\mathbf{Z}}{\min}\,
\mathcal{L}(\mathbf{J},\mathbf{E},\mathbf{Z},\mathbf{Y}_1,\mathbf{Y}_2),
\label{eq:10a}\\
\mathbf{Y}_1
&= \mathbf{Y}_1+\beta (\mathbf{Z}-\mathbf{J}),
\label{eq:10b}\\
\mathbf{Y}_2
&= \mathbf{Y}_2+\beta(\mathbf{X}-\mathbf{XZ}-\mathbf{E}).
\label{eq:10c}
\end{empheq}
\end{subequations}

To characterize the solution of subproblem \eqref{eq:10a}, the optimality conditions with respect to $\mathbf{J}$ and $\mathbf{E}$ are first examined, while $\mathbf{Z}$ and the Lagrange multipliers are kept fixed.

\subsubsection{Proximal Characterization of $\mathbf{J}$}
For fixed $\mathbf{Z}$ and $\mathbf{Y}_1$, subproblem \eqref{eq:10a} can be simplified to
\begin{equation} 
\min_{\mathbf{J}} \|\mathbf{J}\|_{*}
+\langle \mathbf{Y}_1, \mathbf{Z}-\mathbf{J}\rangle
+\frac{\beta}{2}\|\mathbf{Z-J}\|_{F}^{2},
\label{eq:16}
\end{equation}
which has the following first-order optimality condition
\begin{equation}
\mathbf{0} \in \partial \|\mathbf{J}\|_{*} - \mathbf{Y}_1 + \beta(\mathbf{J}-\mathbf{Z}).
\label{eq:17}
\end{equation} 
According to \cite{cai2010singular}, the minimizer is obtained via the proximal operator as follows
\begin{equation}
\mathbf{J}=
\operatorname{prox}_{\frac{1}{\beta}\|\cdot\|_*}
(\mathbf{Z}+\mathbf{Y}_1/\beta).
\label{eq:18}
\end{equation}

\subsubsection{Proximal Characterization of ${\mathbf{E}}$}
Similarly, for fixed $\mathbf{Z}$ and $\mathbf{Y}_2$, subproblem \eqref{eq:10a} can be expressed as
\begin{equation}
\begin{aligned}
\min_{\mathbf{E}} \lambda\|\mathbf{E}\|_{1}
+\langle \mathbf{Y}_2, \mathbf{X}-\mathbf{XZ}-\mathbf{E}\rangle
+\frac{\beta}{2}\|\mathbf{X}-\mathbf{XZ}-\mathbf{E}\|_{F}^{2},
\end{aligned}
\label{eq:19}
\end{equation}
and the first-order optimality condition is
\begin{equation}
\mathbf{0} \in \lambda \partial \|\mathbf{E}\|_{1}
- \mathbf{Y}_2
- \beta(\mathbf{X}-\mathbf{XZ}-\mathbf{E}),
\label{eq:20}
\end{equation}
According to \cite{donoho1995noising}, the proximal operator is given by
\begin{equation}
\mathbf{E}
=
\operatorname{prox}_{\frac{\lambda}{\beta}\|\cdot\|_1}
(\mathbf{X}-\mathbf{XZ}+\mathbf{Y}_2/\beta).
\label{eq:21}
\end{equation}

\subsubsection{Semismooth Newton for $\mathbf{Z}$} The augmented Lagrangian associated with $\mathbf{Z}$ can be written as
\begin{equation}
\begin{aligned}
\min_{\mathbf{Z}}\ 
&\langle \mathbf{Y}_1,\mathbf{Z}-\mathbf{J}\rangle
+\frac{\beta}{2}\|\mathbf{Z}-\mathbf{J}\|_{F}^{2} \\
&+\langle \mathbf{Y}_2, \mathbf{X}-\mathbf{XZ}-\mathbf{E}\rangle
+\frac{\beta}{2}\|\mathbf{X}-\mathbf{XZ}-\mathbf{E}\|_{F}^{2},
\end{aligned}
\label{eq:22}
\end{equation}
and the first-order optimality condition is
\begin{equation}
\mathbf{0}
=
\mathbf{Y}_1+\beta (\mathbf{Z}-\mathbf{J})
-\mathbf{X}^{\top}\mathbf{Y}_2
-\beta \mathbf{X}^{\top}(\mathbf{X}-\mathbf{XZ}-\mathbf{E}).
\label{eq:23}
\end{equation}
By substituting the proximal expressions in \eqref{eq:18} and \eqref{eq:21} into \eqref{eq:23}, it yields 
\begin{equation}
\begin{aligned}
\mathbf{Y}_1
&+\beta(
\mathbf{Z}-\operatorname{prox}_{\frac{1}{\beta}\|\cdot\|_*}
(\mathbf{Z}+\mathbf{Y}_1/\beta)
)
-\mathbf{X}^{\top}\mathbf{Y}_2 \\
&-\beta \mathbf{X}^{\top}(
\mathbf{X}-\mathbf{XZ}-\operatorname{prox}_{\frac{\lambda}{\beta} \|\cdot\|_1}
(\mathbf{X}-\mathbf{XZ}+\mathbf{Y}_2/\beta)
)
=\mathbf{0}.
\end{aligned}
\label{eq:24}
\end{equation}

For simplicity, the left-hand side of the above equation is denoted by $F(\mathbf{Z})$. The resulting nonsmooth equation is then solved using
\setcounter{equation}{14}
\begin{subequations}\label{eq:ssn_update}
\begin{empheq}[left=\empheqlbrace]{align}
V(\mathbf{Z})\Delta \mathbf{Z} \;&= -F(\mathbf{Z}),
\label{eq:25a}\\
\mathbf{Z} \;&= \mathbf{Z}+\eta\Delta \mathbf{Z}.
\label{eq:25b}
\end{empheq}
\end{subequations}
Specifically, an element $V(\mathbf{Z})\in \partial F(\mathbf{Z})$ is first selected from the generalized Jacobian of $F$ at $\mathbf{Z}$, and the corresponding Newton direction $\Delta \mathbf{Z}$ is obtained by solving \eqref{eq:25a} using the conjugate gradient method \cite{zhao2010newtoncg}. The self-representation matrix $\mathbf{Z}$ is then corrected along the Newton direction with a step size $\eta$, where $\eta>0$ controls the magnitude of the Newton correction and improves numerical stability. 

\begin{algorithm}[t]
\caption{Optimization Framework}
\label{alg:lrrdnn}
\textbf{Input:} Data matrix $\mathbf{X}$, parameters
$\{\lambda_k,\beta_k,\eta_k\}_{k=0}^{K-1}$\\
\textbf{Output:} Self-representation matrix $\mathbf{Z}^{K}$\\
\textbf{Initialize:}
$\mathbf{Z}^{0}, \mathbf{J}^{0}, \mathbf{E}^{0}, \mathbf{Y}_1^{0}, \mathbf{Y}_2^{0}$\\
\textbf{for} $k=0,\ldots,K-1$ \textbf{do}
    \begin{algorithmic}[1]
        \STATE Update $\mathbf{J}^{k+1}$ and $\mathbf{E}^{k+1}$ by proximal operators
        \STATE Update $\mathbf{Z}^{k+1}$ by the SNN method
        \STATE Update $\mathbf{Y}_1^{k+1}$ and $\mathbf{Y}_2^{k+1}$
    \end{algorithmic}
\textbf{end for}
\end{algorithm}

\subsubsection{Update Lagrange Multipliers}
Once $\mathbf{J}$, $\mathbf{E}$, and $\mathbf{Z}$ have been obtained, the multipliers $\mathbf{Y}_1$ and $\mathbf{Y}_2$ are updated by
\setcounter{equation}{15}
\begin{subequations}\label{eq:multiplier_update}
\begin{empheq}[left=\empheqlbrace]{align}
\mathbf{Y}_1 &= \mathbf{Y}_1+\beta (\mathbf{Z}-\mathbf{J}),
\label{eq:15a}\\
\mathbf{Y}_2 &= \mathbf{Y}_2+\beta (\mathbf{X}-\mathbf{XZ}-\mathbf{E}).
\label{eq:15b}
\end{empheq}
\end{subequations}
To sum up, our iterative optimization framework for LRRDNN is presented in Algorithm \ref{alg:lrrdnn}. Inspired by the deep unfolding strategy, the network can be constructed with the architecture shown in Fig. \ref{framework_LRRDNN}. Note that the stage-wise parameters, including the regularization coefficient $\lambda_k$, penalty parameter $\beta_k$, and step size $\eta_k$, are independently learned, with $K$ determining the overall network depth.

\subsection{LRRDNN+}

We would like to point out that LRRDNN adopts fixed nuclear-norm and $\ell_1$-norm regularization terms for the self-representation and error components, respectively. To extend this formulation, LRRDNN+ considers the following generalized LRR model 
\begin{equation}
\begin{array}{ll}
\displaystyle \min_{\mathbf{Z},\mathbf{E}}&
 \mathcal{R}(\mathbf{Z})+\lambda\mathcal{S}(\mathbf{E}) \\
\mathrm{s.t.}&
\mathbf{X}=\mathbf{XZ}+\mathbf{E},
\end{array}
\label{eq:plus_model}
\end{equation}
where $\mathcal{R}(\cdot)$ and $\mathcal{S}(\cdot)$ denote
the regularization functions for the self-representation
matrix and error component, respectively.

By introducing $\mathbf{J}=\mathbf{Z}$, the corresponding augmented Lagrangian function is
\begin{equation}
\begin{aligned}
&\mathcal{L}(\mathbf{J},\mathbf{E},\mathbf{Z},\mathbf{Y}_1,\mathbf{Y}_2)
=
\mathcal{R}(\mathbf{J})+\lambda\mathcal{S}(\mathbf{E})
+\langle \mathbf{Y}_1,\mathbf{Z}-\mathbf{J}\rangle \\
&+\frac{\beta}{2}\|\mathbf{Z}-\mathbf{J}\|_F^2
+\langle \mathbf{Y}_2, \mathbf{X}-\mathbf{XZ}-\mathbf{E}\rangle +\frac{\beta}{2}\|\mathbf{X}-\mathbf{XZ}-\mathbf{E}\|_F^2.
\end{aligned}
\label{eq:plus_lagrangian}
\end{equation}
Obviously, the update rules for $\mathbf{J}$, $\mathbf{E}$, $\mathbf{Y}_1$, and $\mathbf{Y}_2$ follow similar procedures to those in LRRDNN. Therefore, the detailed derivations of these subproblems are not repeated here.

Following the optimality conditions with respect to
$\mathbf{J}$ and $\mathbf{E}$, their generalized proximal updates are given by
\begin{subequations}\label{eq:plus_JE}
\begin{empheq}[left=\empheqlbrace]{align}
\mathbf{J}
&=
\operatorname{prox}_{\frac{1}{\beta},\mathcal{R}}
(
\mathbf{Z}+\mathbf{Y}_1/\beta
),
\label{eq:plus_JE_a}\\
\mathbf{E}
&=
\operatorname{prox}_{\frac{\lambda}{\beta},\mathcal{S}}
(
\mathbf{X}-\mathbf{XZ}+\mathbf{Y}_2/\beta
),
\label{eq:plus_JE_b}
\end{empheq}
\end{subequations}
and then the optimality condition with respect to $\mathbf{Z}$ gives
\begin{equation}
\begin{aligned}
&\mathbf{Y}_1
+\beta(
\mathbf{Z}-\operatorname{prox}_{\frac{1}{\beta},\mathcal{R}}
(\mathbf{Z}+\mathbf{Y}_1)/\beta)
)
-\mathbf{X}^{\top}\mathbf{Y}_2 \\
&\quad
-\beta \mathbf{X}^{\top}(
\mathbf{X}-\mathbf{XZ}-
\operatorname{prox}_{\frac{\lambda}{\beta},\mathcal{S}}
(\mathbf{X}-\mathbf{XZ}+\mathbf{Y}_2/\beta)
)
=\mathbf{0}.
\end{aligned}
\label{eq:plus_Z}
\end{equation}

Denote the left-hand side of the above equation by
 $G(\mathbf{Z})$. Then, the update of $\mathbf{Z}$ is
formulated as
\setcounter{equation}{21}
\begin{subequations}\label{eq:ssn_update}
\begin{empheq}[left=\empheqlbrace]{align}
\Delta\mathbf{Z}
&=
\mathcal{H}
(
G(\mathbf{Z}); \Theta),
\label{eq:28a}\\
\mathbf{Z}
&=
\mathbf{Z}+\eta\Delta\mathbf{Z},
\label{eq:28b}
\end{empheq}
\end{subequations}
where $\mathcal{H}(\cdot; \Theta)$ denotes the learnable convolutional solver, $\Theta$ represents its trainable parameters.

\begin{table}[t]
\centering
\renewcommand{\arraystretch}{1.2}
\caption{Detailed information of benchmark datasets.}
\label{tab:datasets}
\resizebox{0.48\textwidth}{!}{
\begin{tabular}{ccccc}
\toprule
\textbf{Datasets}
& \textbf{Samples}
& \textbf{Classes}
& \textbf{Dimensions}
& \textbf{Types} \\
\midrule
ORL        & 400   & 40  & 1024 & Face \\
PalmData25 & 2000  & 100 & 256  & Palmprint \\
FRDUE      & 3040  & 153 & 550  & Face \\
USPS       & 1000  & 10  & 256  & Digits \\
LUNG       & 203   & 5   & 3312 & Biological \\
EYaleB     & 840   & 28  & 4800 & Face \\
MNIST      & 10000 & 10  & 784  & Digits \\
AR         & 3120  & 120 & 2000 & Face \\
\bottomrule
\end{tabular}
}
\end{table}

The overall framework is the same as in Algorithm \ref{alg:lrrdnn}. 
However, unlike the aforementioned LRRDNN, our LRRDNN+ replaces the iterative Newton solver with a lightweight CNN-based solver to estimate the update direction from the residual. The solver consists of two $7\times7$ convolutional layers with single-channel input, intermediate, and output feature maps, separated by a ReLU activation. Separate CNN modules with the same architecture are also employed for the $\mathbf{J}$ and $\mathbf{E}$ updates, with a learnable relaxation coefficient introduced in the $\mathbf{J}$ update, while the dual-variable updates remain unchanged. More details can be found in Fig. \ref{framework_LRRDNN}.

\begin{table*}[t]
\centering
\caption{Clustering performance comparison in terms of ACC (\%) on eight benchmark datasets, where the best results \\ are highlighted in bold.}
\label{tab:acc}
\renewcommand{\arraystretch}{1.2}
\setlength{\tabcolsep}{5pt}
\begin{tabularx}{\textwidth}
{@{}l*{9}{>{\centering\arraybackslash}X}@{}}
\toprule
\textbf{Methods}
& \textbf{ORL}
& \textbf{PalmData25}
& \textbf{FRDUE}
& \textbf{USPS}
& \textbf{LUNG}
& \textbf{EYaleB}
& \textbf{MNIST}
& \textbf{AR}
& \textbf{Average} \\
\midrule

TLRR {\textcolor{blue}{(TPAMI'21)}}
& 59.03 & 77.94 & 74.23 & 40.97
& 64.33 & 80.68 & 33.44 & 36.51 & 58.39 \\

ETLRR {\textcolor{blue}{(KBS'22)}}
& 58.24 & 81.89 & 84.18 & 62.69
& 42.91 & 76.99 & 30.37 & 12.79 & 56.26 \\

IDR {\textcolor{blue}{(TKDE'24)}}
& 73.32 & 95.27 & 95.31 & 79.80
& 86.21 & 81.28 & 58.61 & 72.64 & 80.31 \\

TS1-LLRR {\textcolor{blue}{(KBS'24)}}
& 73.46 & 91.25 & 95.31 & 79.80
& 75.81 & 73.86 & 58.61 & 76.46 & 78.07 \\

JSSC {\textcolor{blue}{(ESWA'25)}}
& 74.53 & 93.80 & 91.35 & 69.62
& 85.52 & 85.96 & 46.78 & 78.52 & 78.26 \\

TFLLRR {\textcolor{blue}{(TSIPN'25)}}
& 68.70 & 93.55 & 96.71 & 74.20
& 63.04 & 71.27 & 48.27 & 71.67 & 73.43 \\

BTLRR {\textcolor{blue}{(SIAM JIS'25)}}
& 53.53 & 92.52 & 94.66 & 55.59
& 66.01 & 79.94 & 37.65 & 61.40 & 67.66 \\

PRO-DSC {\textcolor{blue}{(ICLR'25)}}
& 82.87 & 88.70 & 96.11 & 48.40
& 73.40 & 78.57 & 44.02 & 18.56 & 66.33 \\

ISC {\textcolor{blue}{(TPAMI'26)}}
& 74.75 & 93.55 & 88.19 & 65.30
& 74.88 & 75.59 & 44.02 & 54.42 & 71.34 \\

LIHFSS-DSC {\textcolor{blue}{(Neuro'26)}}
& 81.50 & 95.45 & 94.09 & 66.80
& 57.64 & 85.36 & 66.49 & 81.31 & 78.58 \\

\midrule

 \rowcolor{gray!15} LRRDNN {\textcolor{blue}{(Ours)}}
& 75.25 & 97.45 & 97.24 & 80.50
& 87.69 & 83.21 & 54.93 & 73.14 & 81.18 \\

 \rowcolor{gray!15} LRRDNN+ {\textcolor{blue}{(Ours)}}
& \textbf{98.75} & \textbf{99.35} & \textbf{98.72}
& \textbf{99.40} & \textbf{94.09} & \textbf{99.09}
& \textbf{93.43} & \textbf{89.95}
& \textbf{96.60} \\
\bottomrule
\end{tabularx}
\end{table*}

\begin{table*}[t]
\centering
\renewcommand{\arraystretch}{1.2}
\caption{Clustering performance comparison in terms of NMI (\%) on eight benchmark datasets, where the best results \\ are highlighted in bold.}
\label{tab:nmi}
\setlength{\tabcolsep}{5pt}
\begin{tabularx}{\textwidth}
{@{}l*{9}{>{\centering\arraybackslash}X}@{}}
\toprule
\textbf{Methods}
& \textbf{ORL}
& \textbf{PalmData25}
& \textbf{FRDUE}
& \textbf{USPS}
& \textbf{LUNG}
& \textbf{EYaleB}
& \textbf{MNIST}
& \textbf{AR}
& \textbf{Average} \\
\midrule

TLRR {\textcolor{blue}{(TPAMI'21)}}
& 74.97 & 90.82 & 89.04 & 33.85
& 46.34 & 89.31 & 24.57 & 61.34 & 63.78 \\

ETLRR {\textcolor{blue}{(KBS'22)}}
& 75.45 & 92.85 & 94.84 & 51.38
& 22.32 & 87.54 & 21.84 & 39.81 & 60.75 \\

IDR {\textcolor{blue}{(TKDE'24)}}
& 86.20 & 98.58 & 98.56 & 68.55
& 63.12 & 58.59 & 59.59 & 86.54 & 77.47 \\

TS1-LLRR {\textcolor{blue}{(KBS'24)}}
& 84.73 & 97.49 & 96.56 & 66.81
& 52.13 & 83.04 & 44.48 & 89.33 & 76.82 \\

JSSC {\textcolor{blue}{(ESWA'25)}}
& 85.87 & 98.29 & 97.32 & 21.92
& 63.42 & 93.14 & 46.60 & 90.57 & 74.64 \\

TFLLRR {\textcolor{blue}{(TSIPN'25)}}
& 83.63 & 98.32 & 99.34 & 74.49
& 47.54 & 82.33 & 44.63 & 91.04 & 77.66 \\

BTLRR {\textcolor{blue}{(SIAM JIS'25)}}
& 70.14 & 97.70 & 98.21 & 55.44
& 43.84 & 89.38 & 28.69 & 89.87 & 71.66 \\

PRO-DSC {\textcolor{blue}{(ICLR'25)}}
& 92.40 & 97.09 & 98.96 & 38.04
& 31.52 & 86.53 & 33.47 & 46.02 & 65.50 \\

ISC {\textcolor{blue}{(TPAMI'26)}}
& 85.93 & 97.52 & 96.65 & 61.36
& 55.27 & 87.64 & 32.09 & 78.71 & 74.40 \\

LIHFSS-DSC {\textcolor{blue}{(Neuro'26)}}
& 89.01 & 99.24 & 98.26 & 58.44
& 47.73 & 91.99 &72.10 & 91.94 & 81.09 \\

\midrule

\rowcolor{gray!15}LRRDNN {\textcolor{blue}{(Ours)}}
& 86.24 & 98.91 & 98.74 & 70.08
& 71.16 & 90.26 & 52.31 & 86.27 & 81.75 \\

\rowcolor{gray!15}LRRDNN+ {\textcolor{blue}{(Ours)}}
& \textbf{98.98} & \textbf{99.53} & \textbf{99.40}
& \textbf{98.60} & \textbf{85.94} & \textbf{98.91}
& \textbf{97.27} & \textbf{96.77}
& \textbf{96.93} \\

\bottomrule
\end{tabularx}
\end{table*}

\begin{figure*}[t]
    \centering
    \subfigcapskip=-1pt
    \subfigure[ORL]{
        \label{a}
        \centering
        \includegraphics[width=4.3cm]{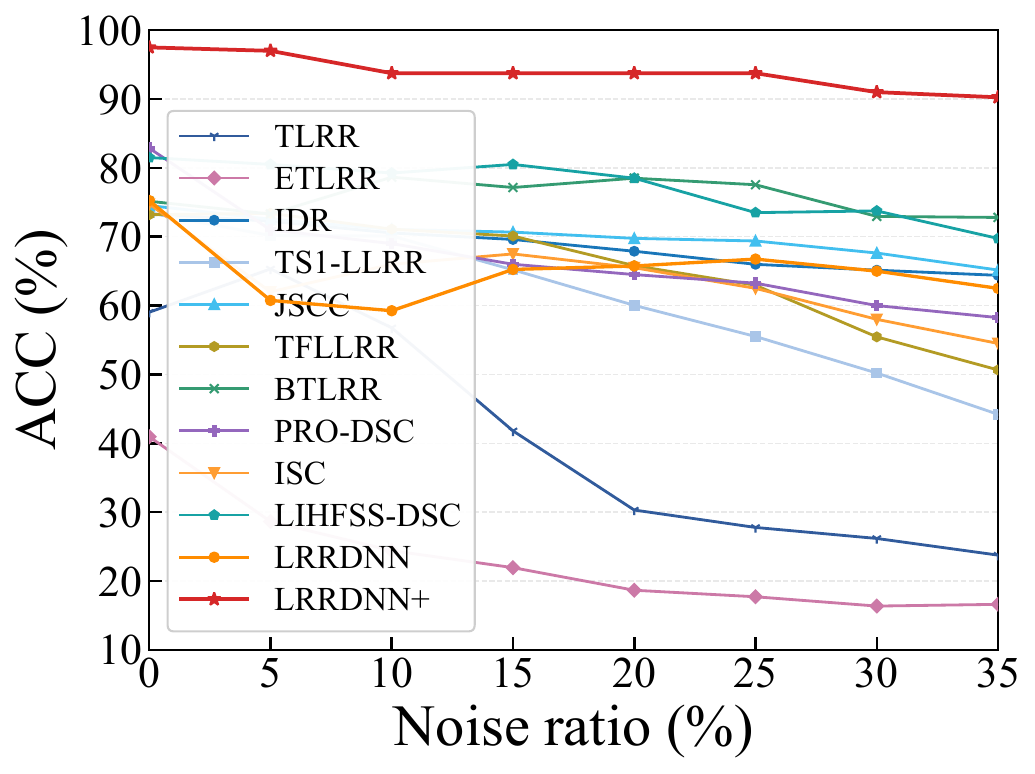}
    }\hspace{-2mm}
    \subfigcapskip=-1pt
    \subfigure[PalmData25]{
        \label{b}
        \centering
        \includegraphics[width=4.3cm]{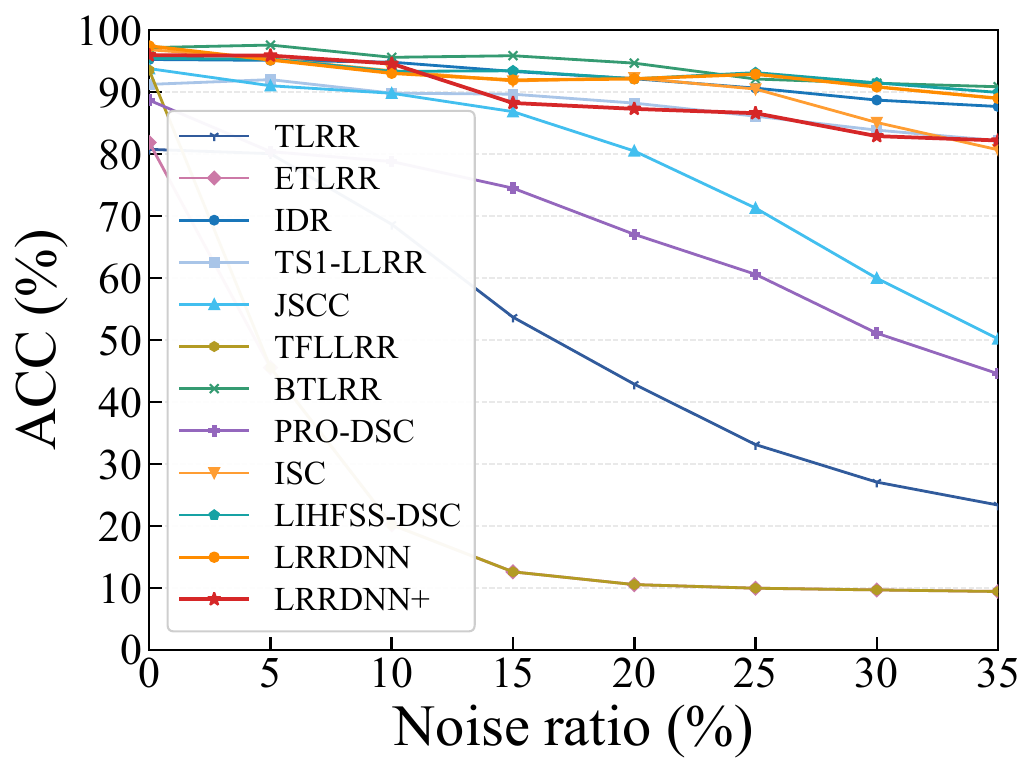}
    }\hspace{-2mm}
    \subfigcapskip=-1pt
    \subfigure[FRDUE]{
        \label{c}
        \centering
        \includegraphics[width=4.3cm]{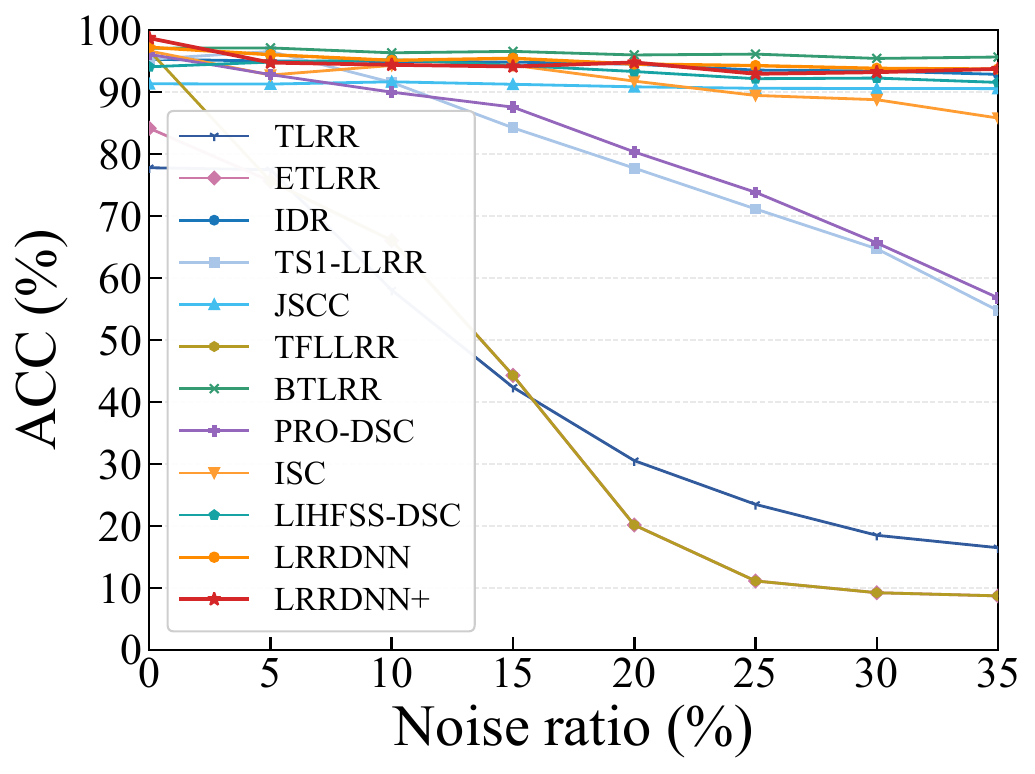}
    }\hspace{-2mm}
    \subfigcapskip=-1pt
    \subfigure[USPS]{
        \label{d}
        \centering
        \includegraphics[width=4.3cm]{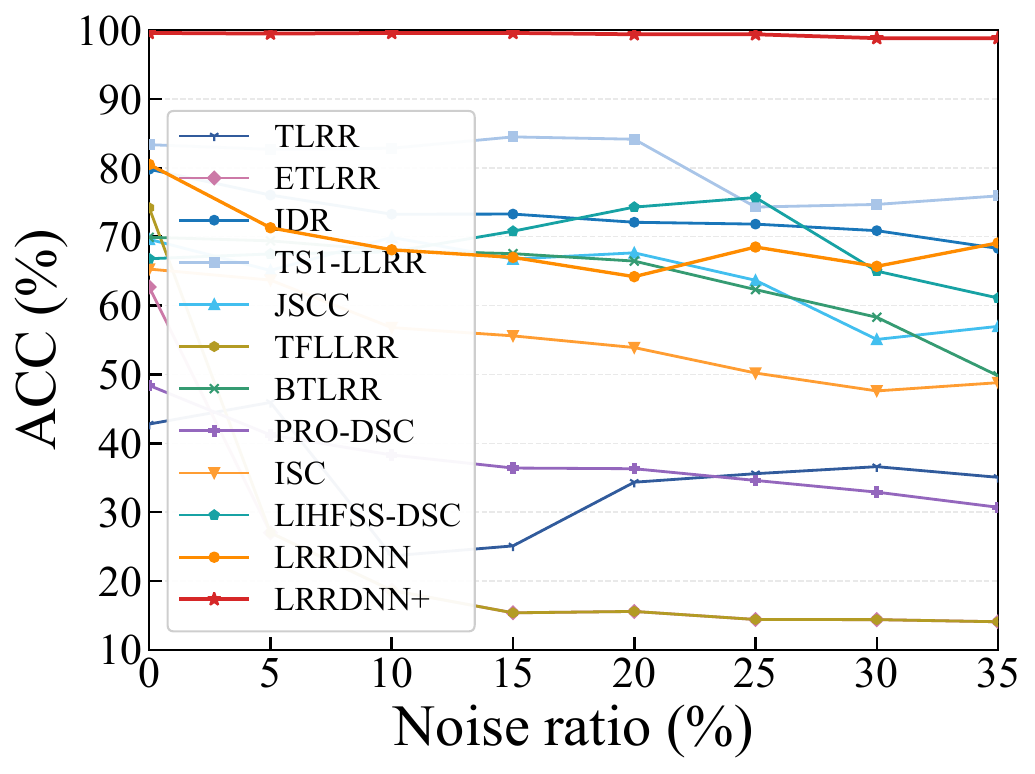}
    }\hspace{-2mm}

    \subfigure[LUNG]{
        \label{e}
        \centering
        \includegraphics[width=4.3cm]{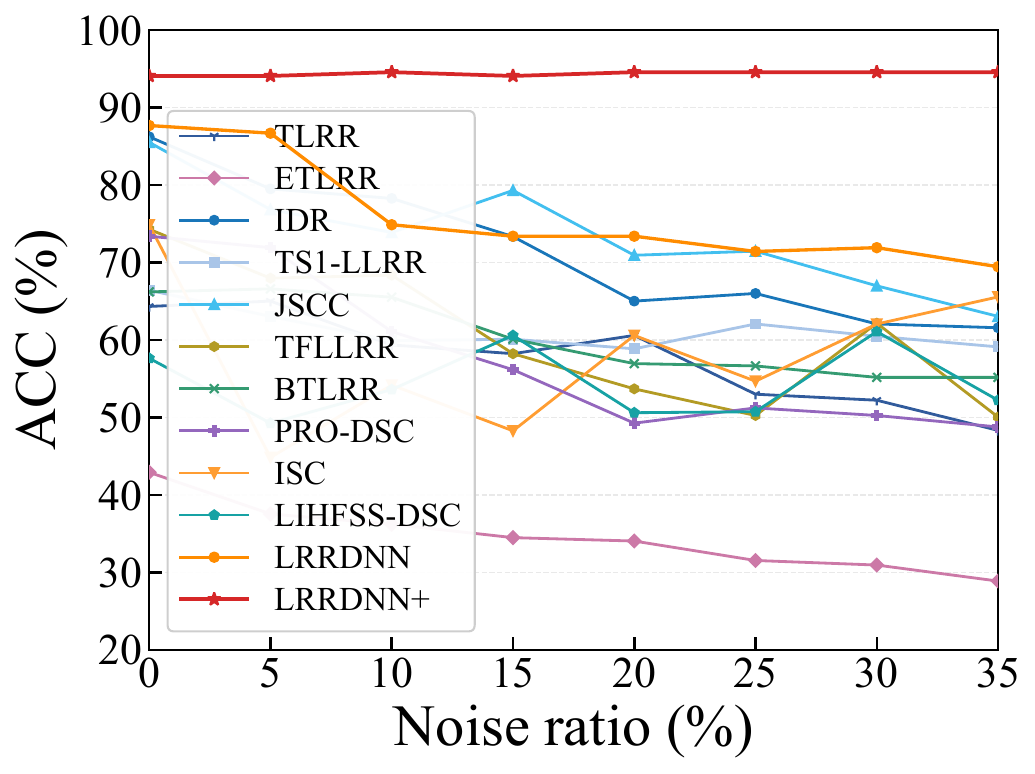}
    }\hspace{-2mm}
    \subfigcapskip=-1pt
    \subfigure[EYaleB]{
        \label{f}
        \centering
        \includegraphics[width=4.3cm]{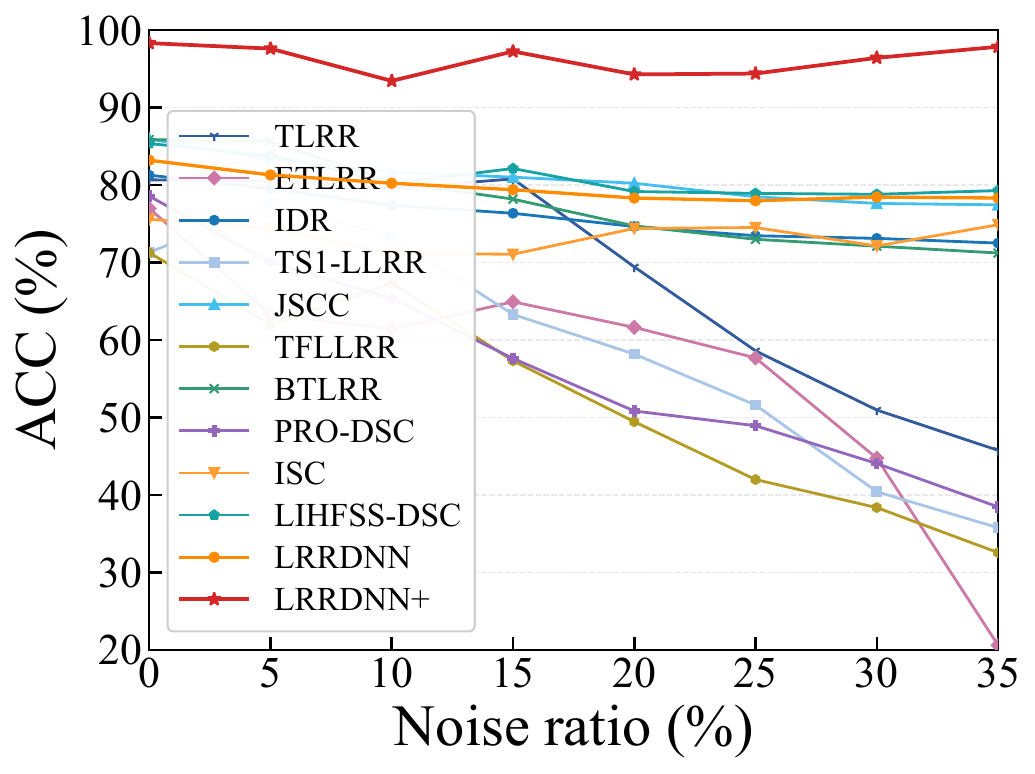}
    }\hspace{-2mm}
    \subfigcapskip=-1pt
    \subfigure[MNIST]{
        \label{g}
        \centering
        \includegraphics[width=4.3cm]{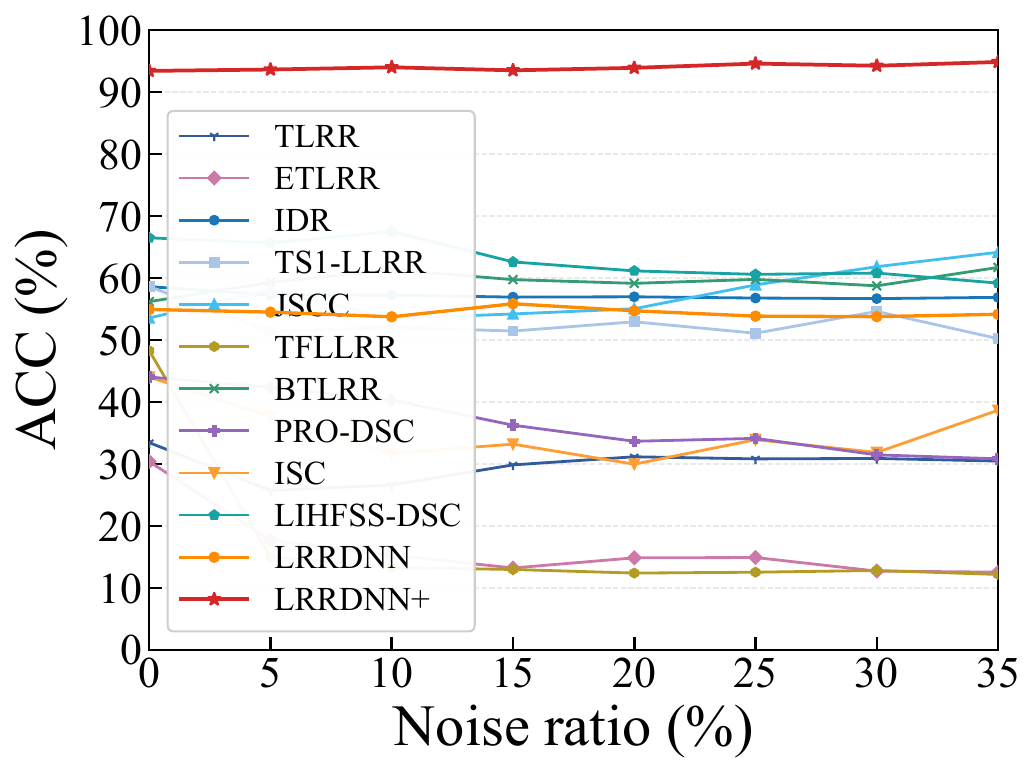}
    }\hspace{-2mm}
    \subfigcapskip=-1pt
    \subfigure[AR]{
        \label{h}
        \centering
        \includegraphics[width=4.3cm]{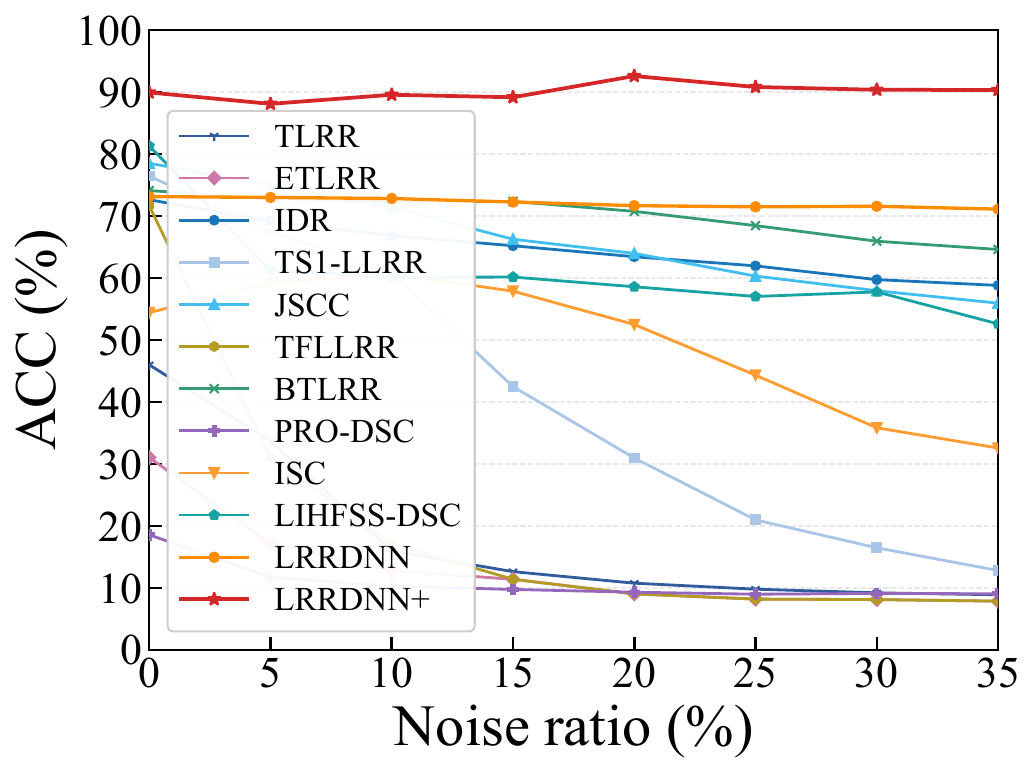}
    }\hspace{-2mm}
    \vspace{-0.1cm}
\caption{Robustness comparison of different methods in terms of ACC on eight benchmark datasets under varying noise ratios.} \label{ROBUST_ACC}
\end{figure*}

\begin{figure*}[t]
    \centering
    \subfigcapskip=-1pt
    \subfigure[ORL]{
        \label{a}
        \centering
        \includegraphics[width=4.3cm]{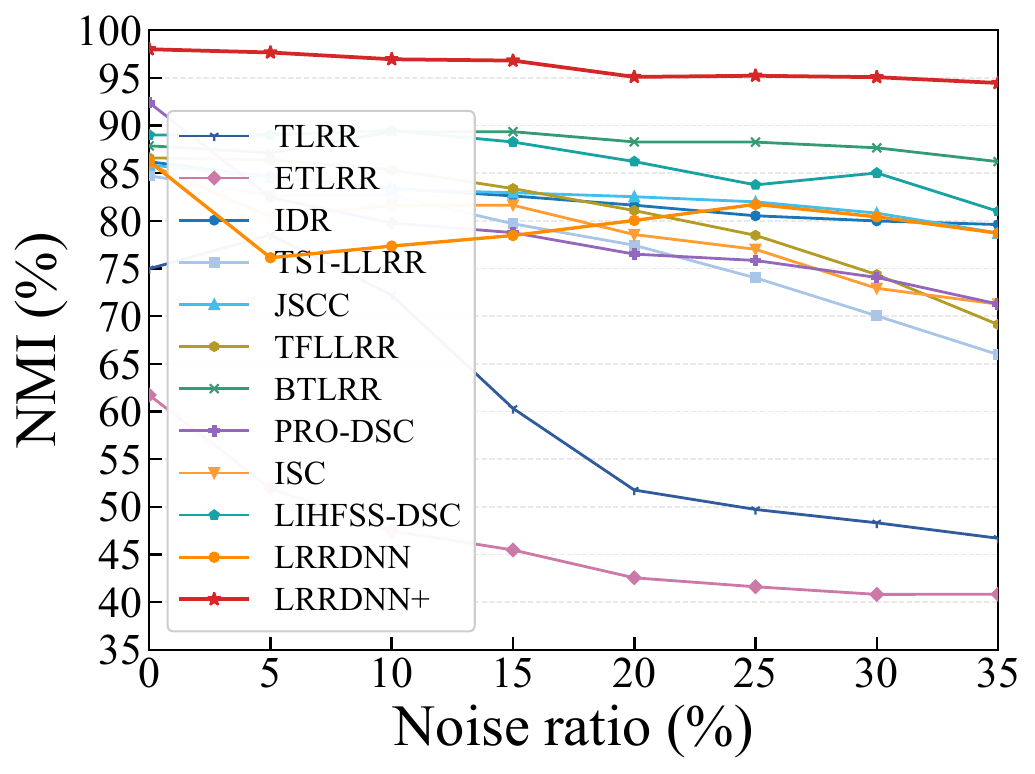}
    }\hspace{-2mm}
    \subfigcapskip=-1pt
    \subfigure[PalmData25]{
        \label{b}
        \centering
        \includegraphics[width=4.3cm]{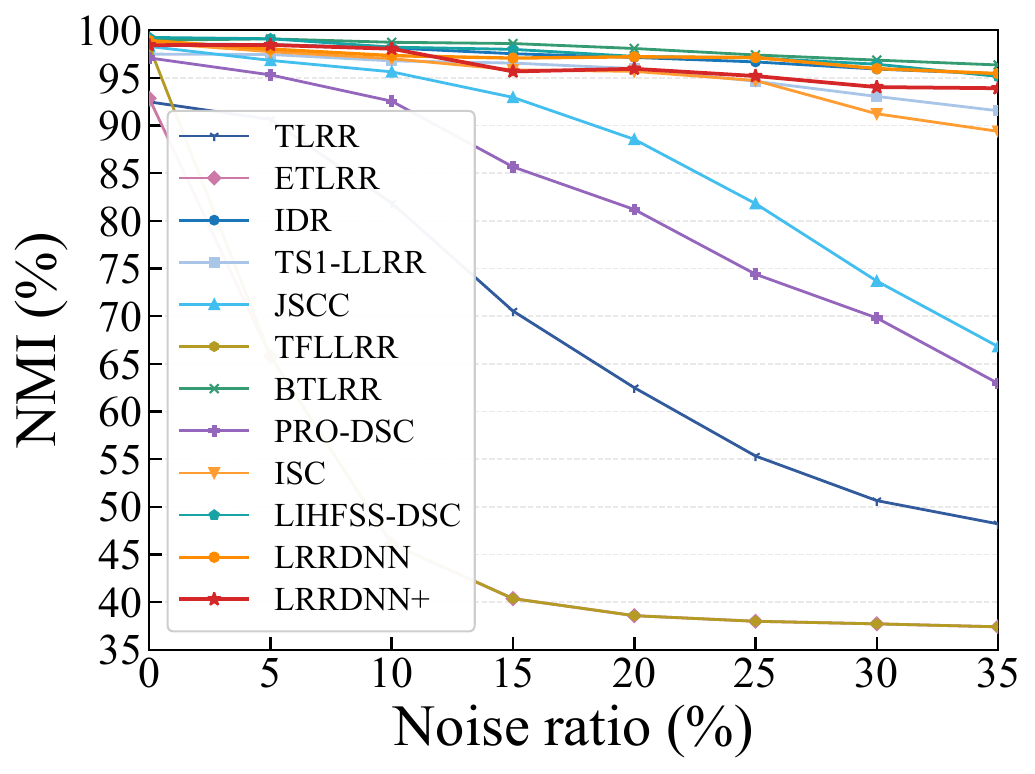}
    }\hspace{-2mm}
    \subfigcapskip=-1pt
    \subfigure[FRDUE]{
        \label{c}
        \centering
        \includegraphics[width=4.3cm]{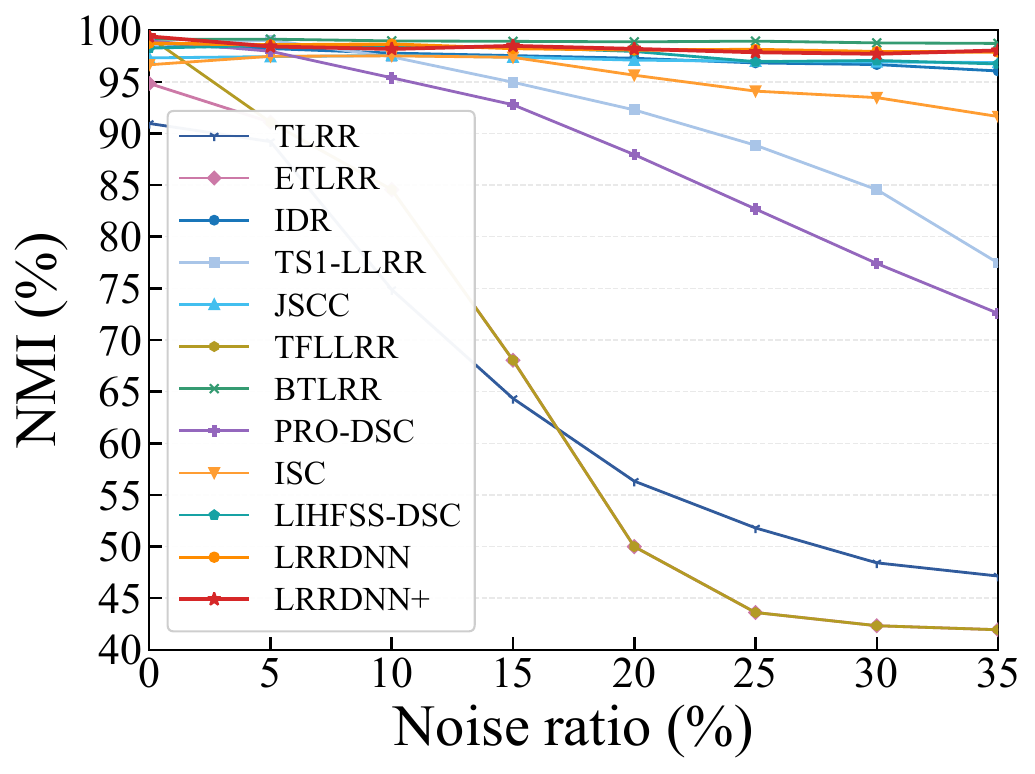}
    }\hspace{-2mm}
    \subfigcapskip=-1pt
    \subfigure[USPS]{
        \label{d}
        \centering
        \includegraphics[width=4.3cm]{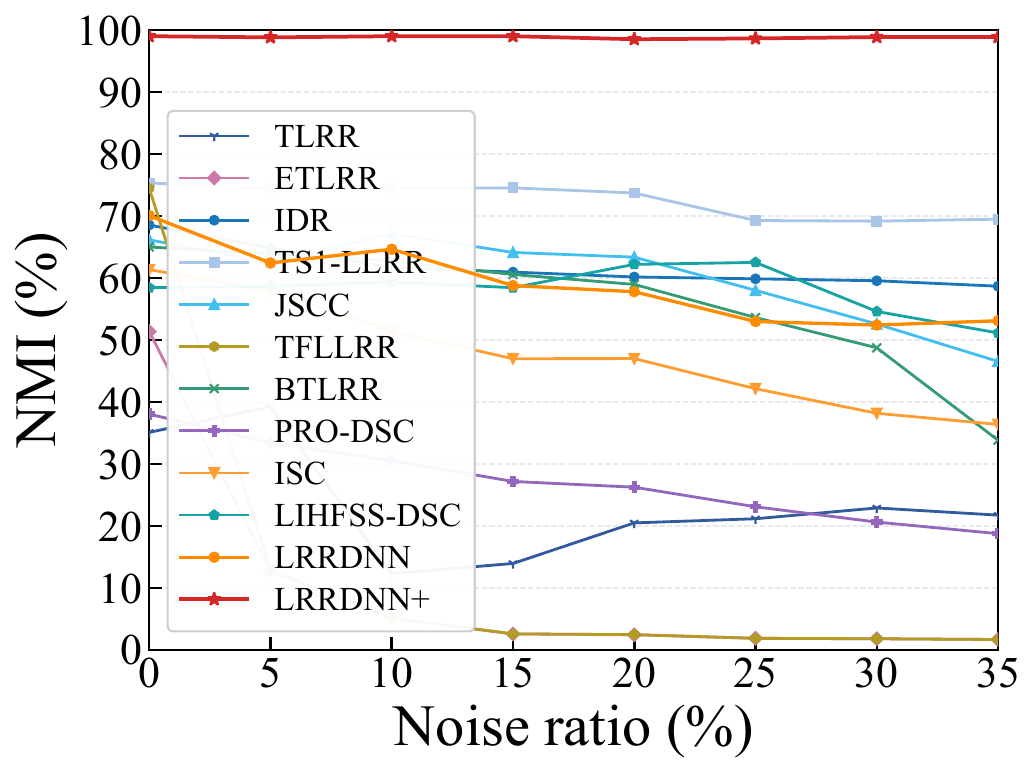}
    }\hspace{-2mm}

    \subfigure[LUNG]{
        \label{e}
        \centering
        \includegraphics[width=4.3cm]{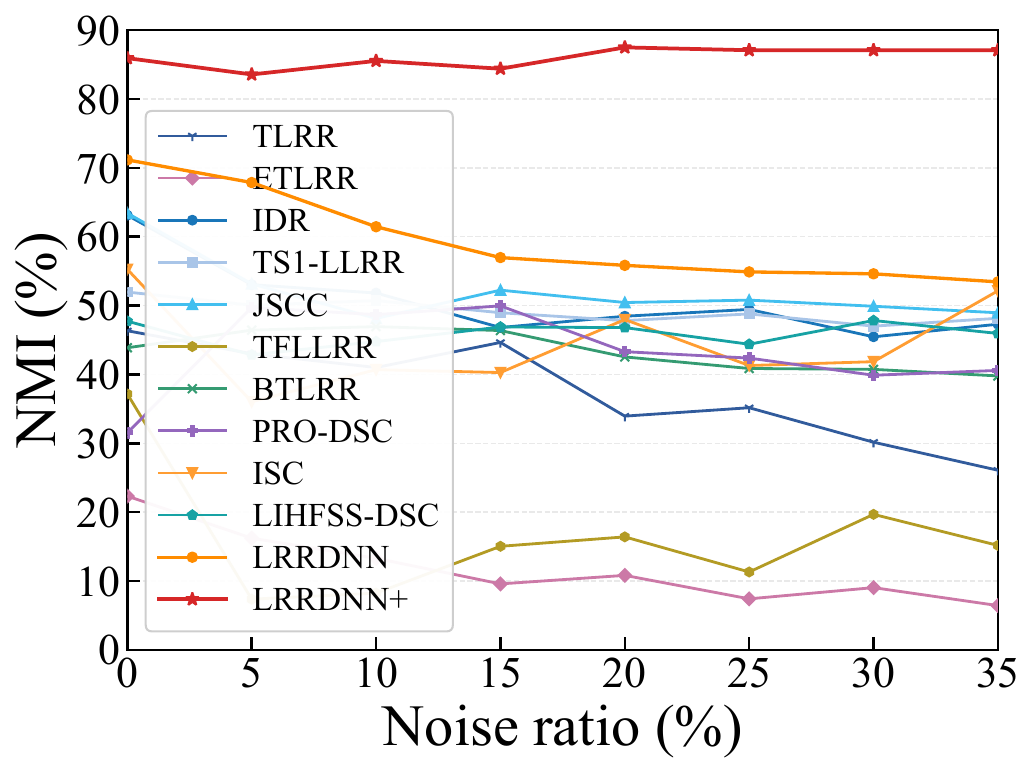}
    }\hspace{-2mm}
    \subfigcapskip=-1pt
    \subfigure[EYaleB]{
        \label{f}
        \centering
        \includegraphics[width=4.3cm]{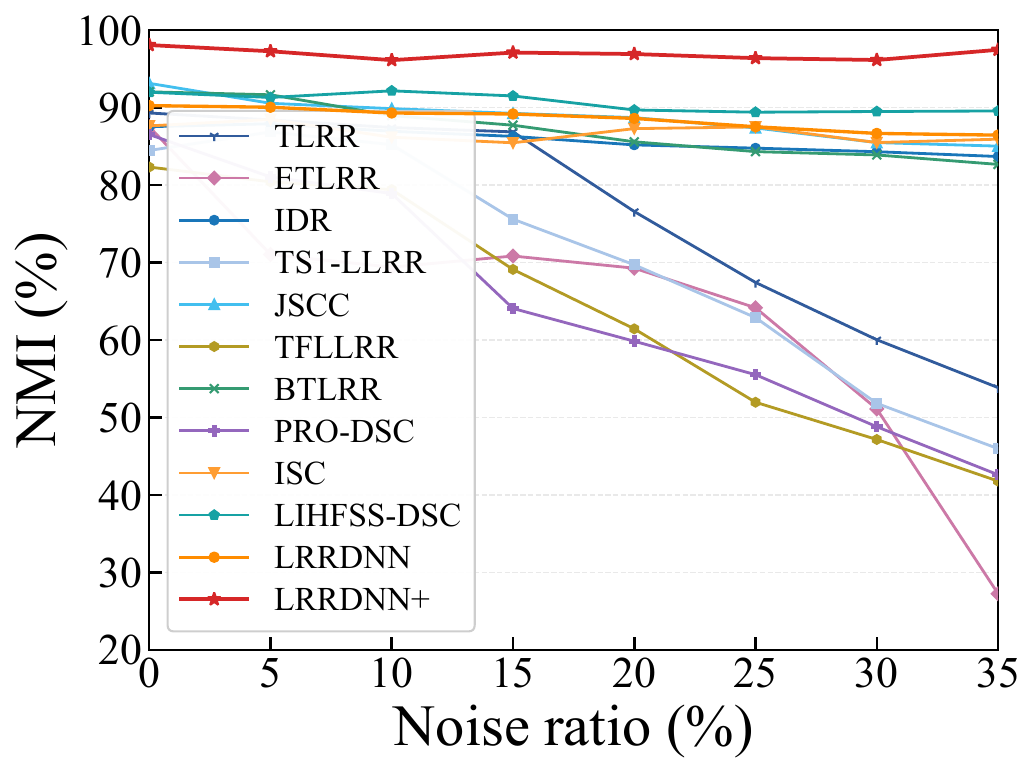}
    }\hspace{-2mm}
    \subfigcapskip=-1pt
    \subfigure[MNIST]{
        \label{g}
        \centering
        \includegraphics[width=4.3cm]{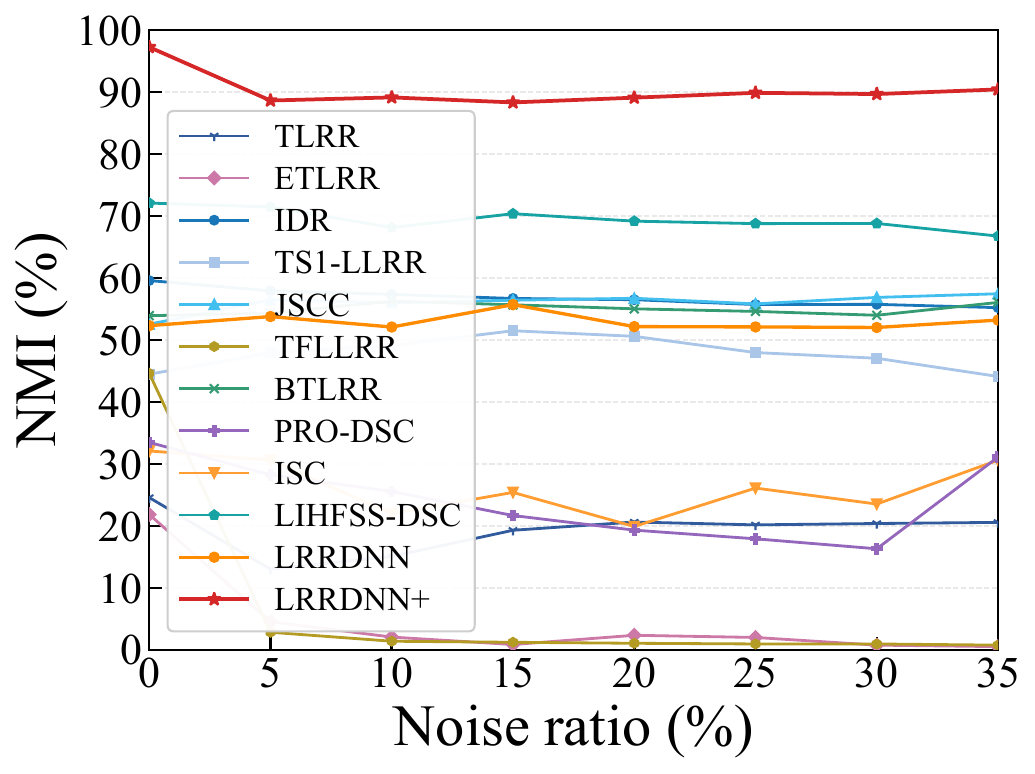}
    }\hspace{-2mm}
    \subfigcapskip=-1pt
    \subfigure[AR]{
        \label{h}
        \centering
        \includegraphics[width=4.3cm]{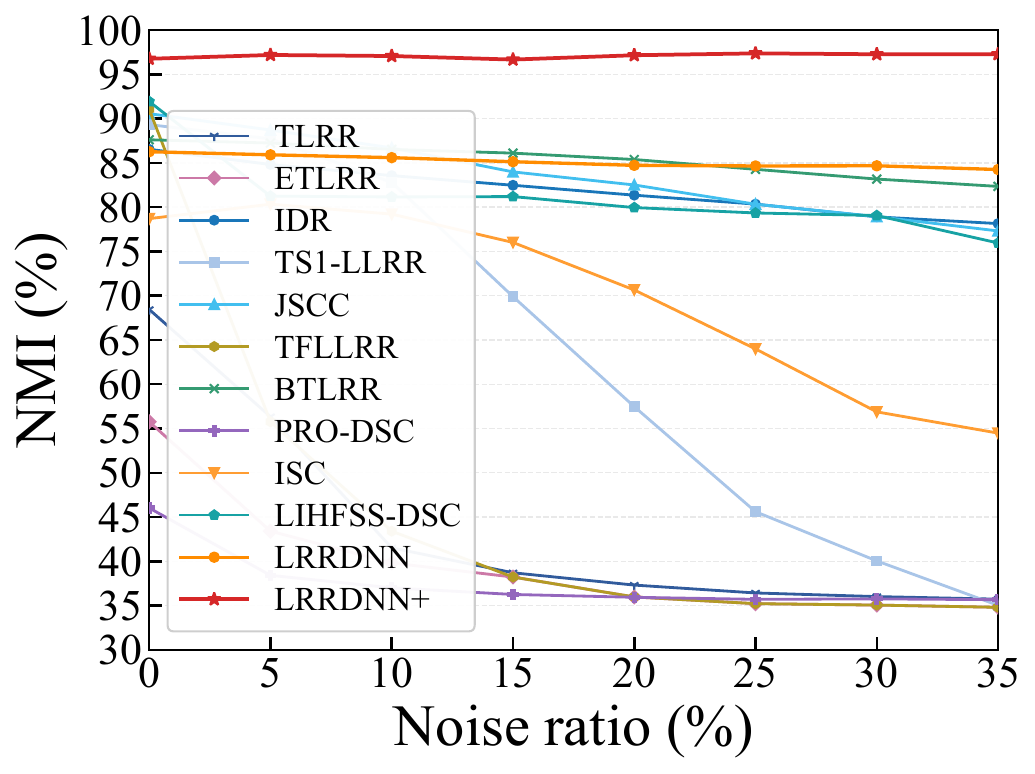}
    }\hspace{-2mm}
    \vspace{-0.1cm}
\caption{Robustness comparison of different methods in terms of NMI on eight benchmark datasets under varying noise ratios.}\label{ROBUST_NMI}
\end{figure*}

\subsection{Training Loss}
The proposed LRRDNN and LRRDNN+ are trained by minimizing a composite
objective function consisting of a self-expression loss, a structural regularization term, and a function-consistency loss:
\begin{equation}
L_{\mathrm{total}}
=
L_{\mathrm{self}}
+
L_{\mathrm{reg}}
+
\sigma L_{\mathrm{fun}}.
\label{eq:loss_total}
\end{equation}

The self-expression loss is defined as
\begin{equation}
L_{\mathrm{self}}
=
\|\mathbf{X}-\mathbf{X}\mathbf{Z}-\mathbf{E}\|_F^2
+
\gamma\|\mathbf{E}\|_1,
\label{eq:loss_self}
\end{equation}
where $\operatorname{diag}(\mathbf{Z})=\mathbf{0}$ is imposed
to prevent the trivial self-representation solution. 
Besides, a graph-based regularization term is employed
to promote a more discriminative and block-diagonal structure
in the learned representation, defined as
\begin{equation}
L_{\mathrm{reg}}
=
\operatorname{Tr}(\mathbf{L})
=
\sum_{i,j}
(\mathbf{A})_{ij}
\|\mathbf{z}_i-\mathbf{z}_j\|_2^2,
\label{eq:loss_reg}
\end{equation}
where the affinity matrix $\mathbf{A}$ is constructed as
\begin{equation}
\mathbf{A}
=
\frac{1}{2}
(
|\mathbf{Z}|+|\mathbf{Z}^{\top}|
).
\label{eq:affinity}
\end{equation}
This regularization encourages samples with strong affinity
to have similar representation patterns, thereby facilitating
subsequent subspace clustering tasks. Moreover, to encourage the output of each unfolding stage to satisfy
the underlying Newton residual condition, the
function-consistency loss is introduced as
\begin{equation}
L_{\mathrm{fun}}
=
\frac{1}{H}
\sum_{h=1}^{H}
\|F(\mathbf{Z})\|_1,\quad
L_{\mathrm{fun}}
=
\frac{1}{H}
\sum_{h=1}^{H}
\|G(\mathbf{Z})\|_1
\label{eq:loss_fun}
\end{equation}
for LRRDNN and LRRDNN+, respectively. Here, $h=1,2,\ldots,H$ denotes the network layer.

\section{Numerical Studies}\label{Numerical Studies}
This section presents numerical experiments to evaluate the proposed LRRDNN and LRRDNN+ by comparing them with ten state-of-the-art subspace clustering methods, including TLRR \cite{zhou2021tensor},
ETLRR \cite{du2022enhanced}, 
IDR \cite{wei2023learning},
TS1-LLRR \cite{hu2024subspace},
JSSC \cite{zhu2025joint},
TFLLRR \cite{liu2025efficient},
BTLRR \cite{ding2025bilateral}, PRO-DSC \cite{meng2025exploring}, ISC \cite{zhang2026interpretable}, and LIHFSS-DSC \cite{sindicic2026lihfss}.

\begin{figure*}[t]
    \centering
    \noindent
    \begin{minipage}[t]{0.24\textwidth}
        \centering
        \includegraphics[width=\linewidth]
        {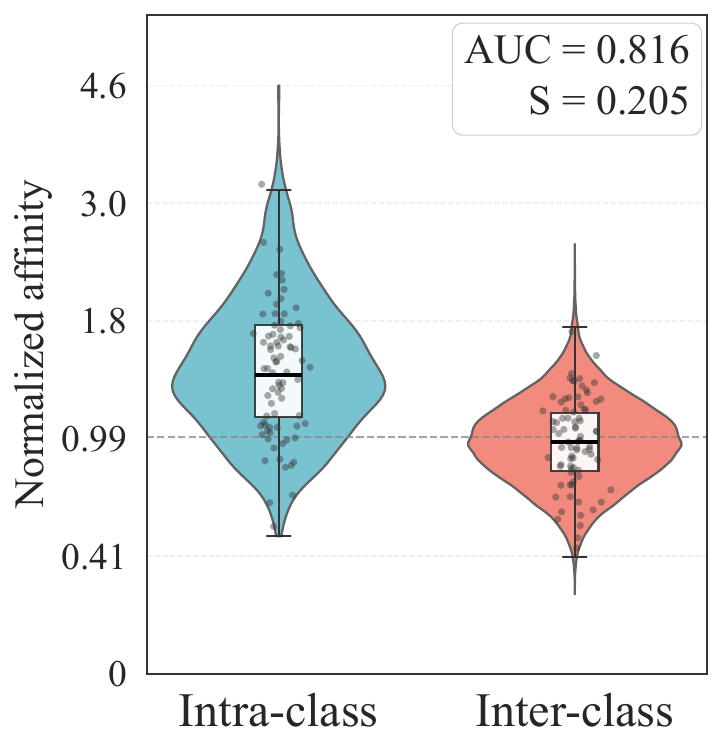} 
        {\footnotesize (a) TLRR}
    \end{minipage}\hfill
    \begin{minipage}[t]{0.24\textwidth}
        \centering
        \includegraphics[width=\linewidth]
        {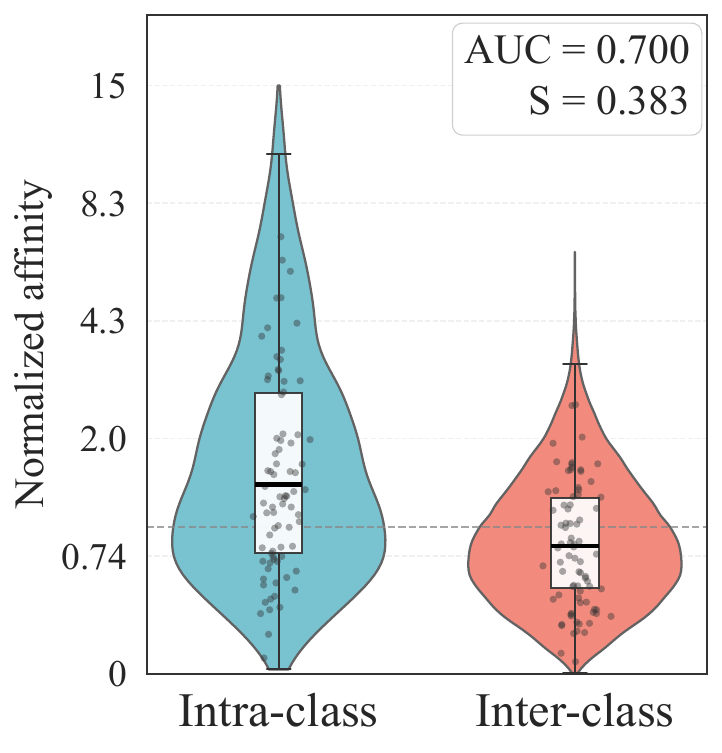}
        {\footnotesize (b) ETLRR}
    \end{minipage}\hfill
    \begin{minipage}[t]{0.24\textwidth}
        \centering
        \includegraphics[width=\linewidth]
        {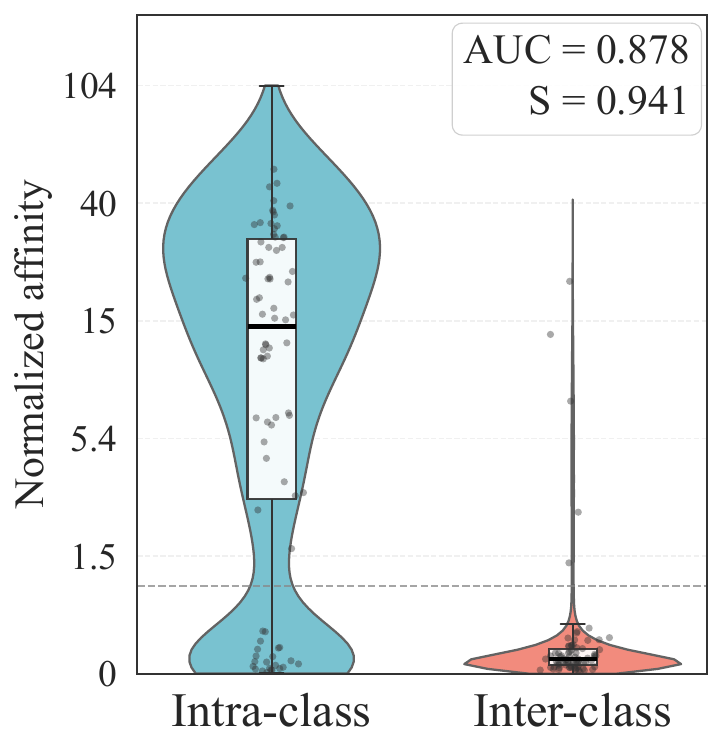}
        {\footnotesize (c) IDR}
    \end{minipage}\hfill
    \begin{minipage}[t]{0.24\textwidth}
        \centering
        \includegraphics[width=\linewidth]
        {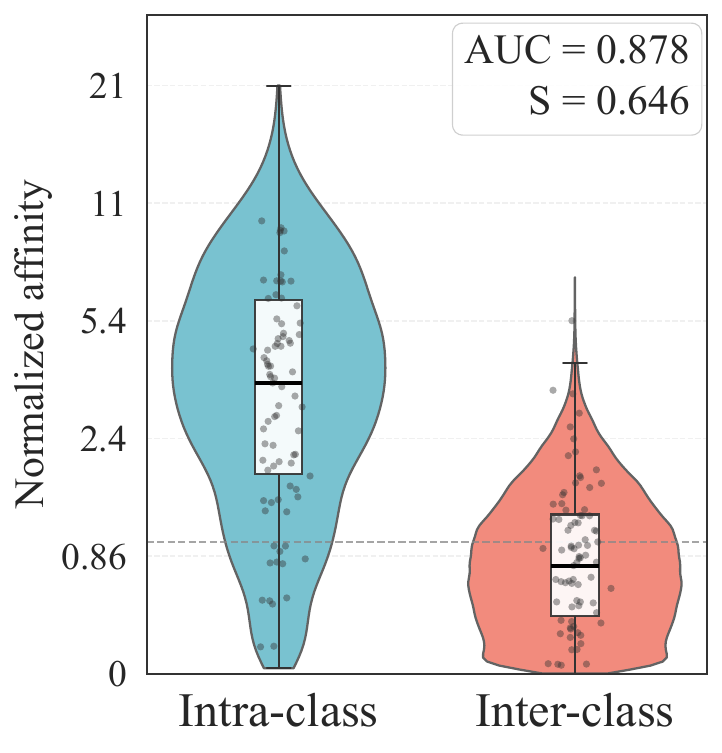}
        {\footnotesize (d) TS1-LLRR}
    \end{minipage}

    \par\vspace{3mm}

    \noindent
    \begin{minipage}[t]{0.24\textwidth}
        \centering
        \includegraphics[width=\linewidth]
        {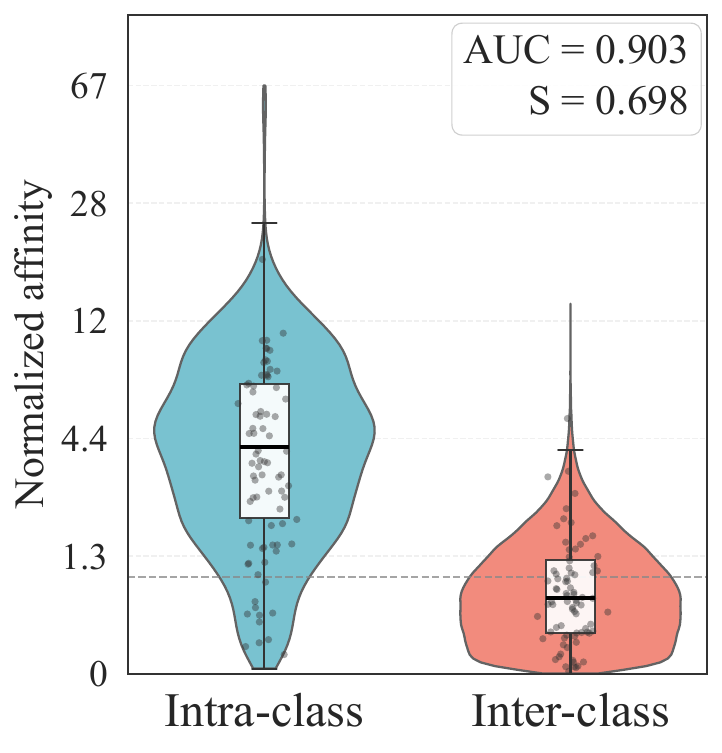}
        {\footnotesize (e) JSSC}
    \end{minipage}\hfill
    \begin{minipage}[t]{0.24\textwidth}
        \centering
        \includegraphics[width=\linewidth]
        {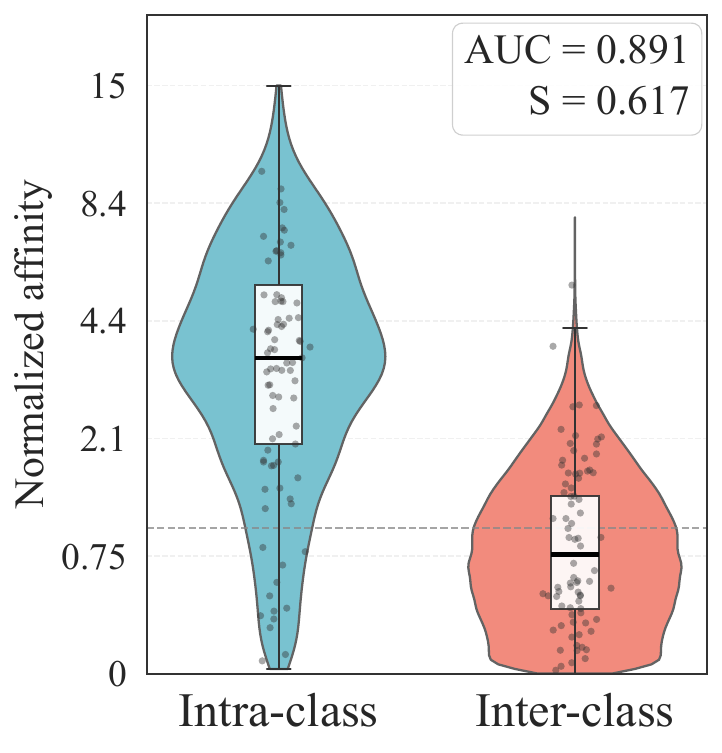}
        {\footnotesize (f) TFLLRR}
    \end{minipage}\hfill
    \begin{minipage}[t]{0.24\textwidth}
        \centering
        \includegraphics[width=\linewidth]
        {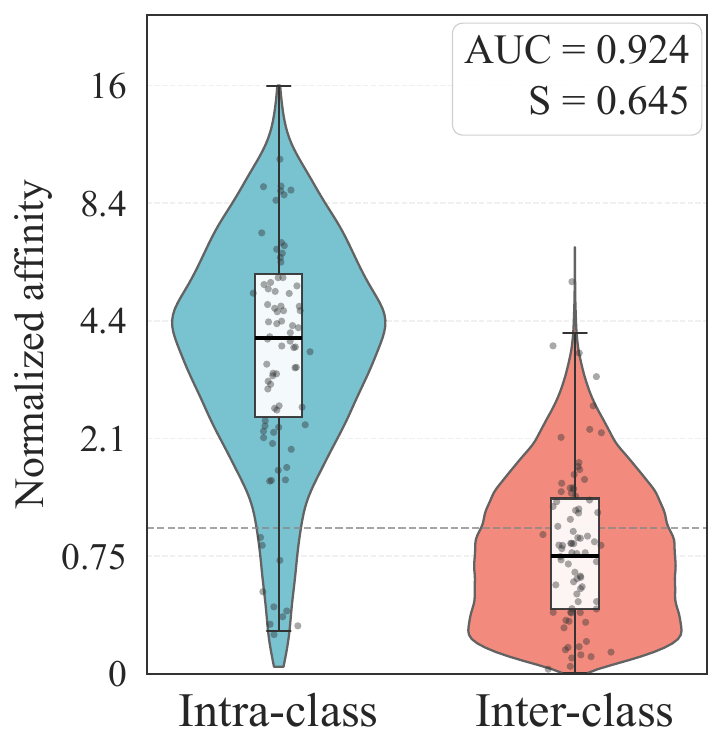}
        {\footnotesize (g) BTLRR}
    \end{minipage}\hfill
    \begin{minipage}[t]{0.24\textwidth}
        \centering
        \includegraphics[width=\linewidth]
        {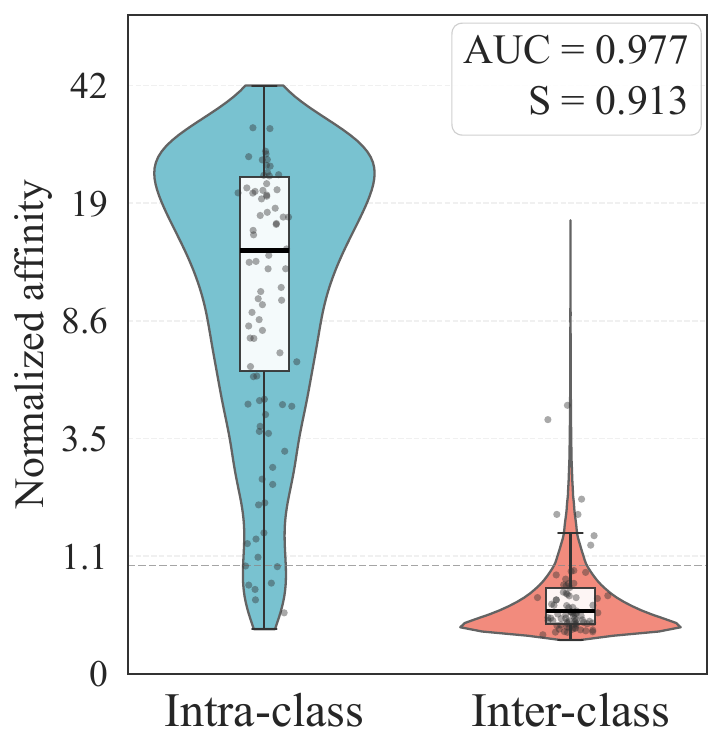}
        {\footnotesize (l) PRO-DSC}
    \end{minipage}
    \par\vspace{3mm}

    \noindent
    \begin{minipage}[t]{0.24\textwidth}
        \centering
        \includegraphics[width=\linewidth]
        {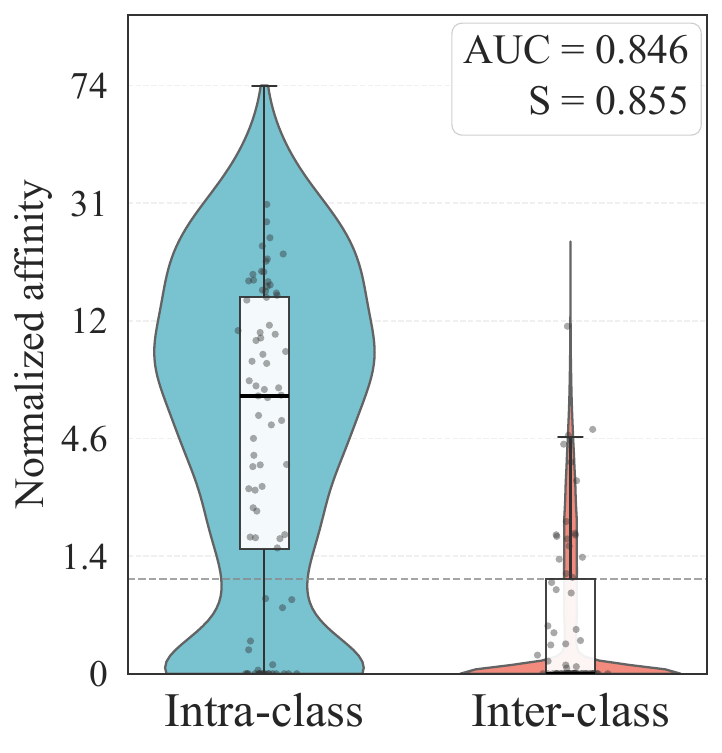}
        {\footnotesize (h) ISC}
    \end{minipage}\hfill
    \begin{minipage}[t]{0.24\textwidth}
        \centering
        \includegraphics[width=\linewidth]
        {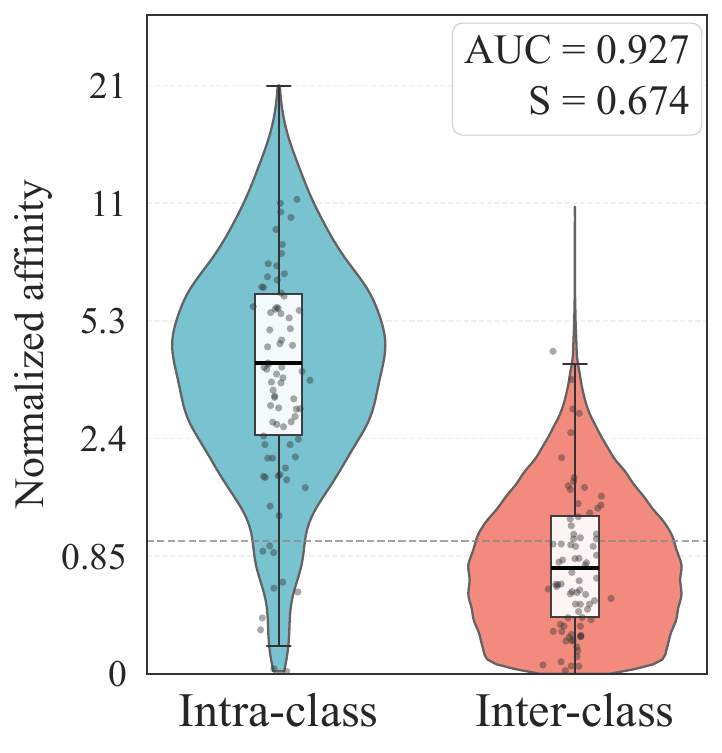}
        {\footnotesize (k) LIHFSS-DSC}
    \end{minipage}\hfill
    \begin{minipage}[t]{0.24\textwidth}
        \centering
        \includegraphics[width=\linewidth]
        {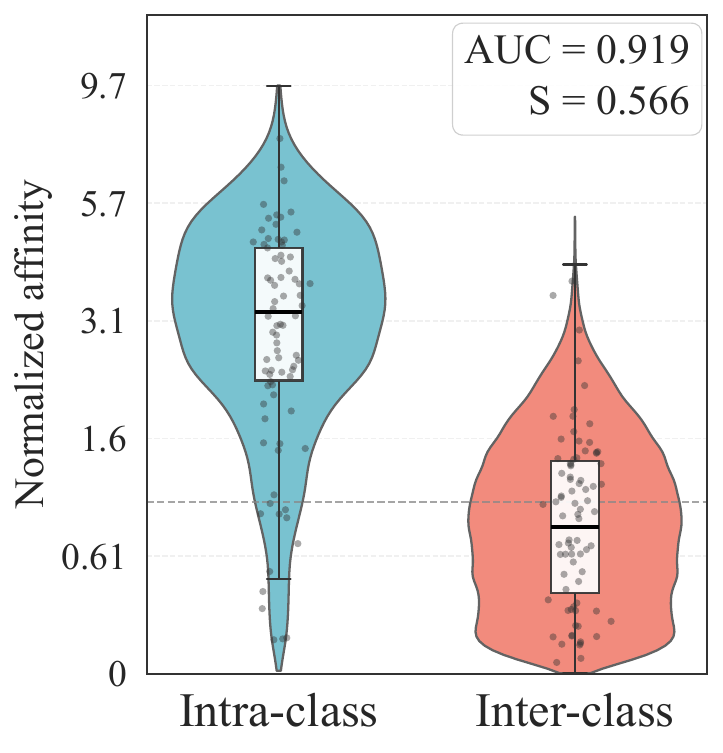}
        {\footnotesize (i) LRRDNN}
    \end{minipage}\hfill
    \begin{minipage}[t]{0.24\textwidth}
        \centering
        \includegraphics[width=\linewidth]
        {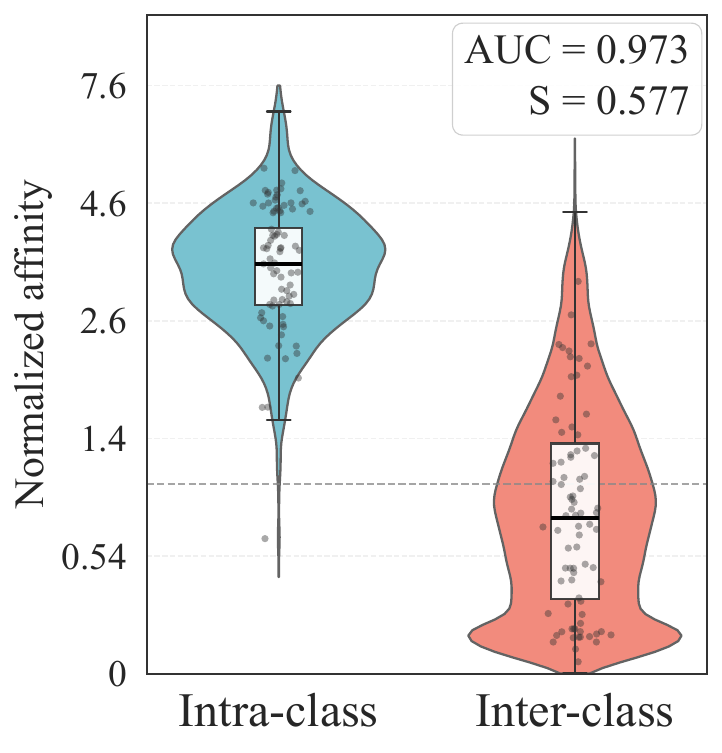}
        {\footnotesize (j) LRRDNN+}
    \end{minipage}
    \caption{Visual comparison of intra-class and inter-class affinity distributions and their discriminative characteristics on the ORL dataset.}
    \label{fig:affinity_distribution}
\end{figure*}

Subsection \ref{Experimental Setup} describes the benchmark datasets, parameter settings, and evaluation metrics. Subsection \ref{Clustering Results} reports the clustering results with robust analysis. Subsection \ref{Ablation Experiments} presents the ablation studies, while Subsection \ref{Discussions} provides further discussions on low-rank properties, unfolding sensitivity, computational efficiency, and statistical analysis.

\subsection{Experimental Setup}\label{Experimental Setup}
\subsubsection{Dataset Description}
In the experiments, eight benchmark datasets are used to evaluate the clustering performance across different scales, including ORL\footnote{\url{https://github.com/weilyshmtu/AGCSC}}, PalmData25\footnote{\url{https://www.scholat.com/xjchensz}}, FRDUE\footnote{\url{https://cswww.essex.ac.uk/mv/allfaces/faces94.html}}, USPS\footnote{\url{https://jundongl.github.io/scikit-feature/datasets.html}\label{web-data}}, LUNG\textsuperscript{\ref{web-data}}, EYaleB\footnote{\url{https://github.com/MengDing56}}, MNIST\footnote{\url{https://github.com/sunsided/mnist-matlab}}, and AR\footnote{\url{http://www2.ece.ohio-state.edu/aleix/ARdatabase.html}}.
These datasets span face recognition, handwritten digit recognition,
biomedical analysis, and other high-dimensional data scenarios. Detailed
statistics  are reported in Table \ref{tab:datasets}. 

\subsubsection{Parameter Settings}
For a fair comparison, the parameters of the competing
methods are set according to the default configurations in their publicly
available implementations or the recommended settings reported in the
corresponding papers. The number of clusters is fixed to the ground-truth
number of categories for each dataset.
Both LRRDNN and LRRDNN+ are implemented in PyTorch and trained for
500 epochs on each dataset using an NVIDIA GeForce RTX 4090 GPU.
The Adam optimizer is adopted with an initial learning rate of
$1\times10^{-4}$, and the random seed is fixed at 42 for reproducibility.
The stage-wise parameters $\beta_k$, $\lambda_k$, and $\eta_k$ are
initialized to 0.1 and optimized during training.
In addition, the parameter $\sigma$ in \eqref{eq:loss_total} is set 0.01, $\gamma$ in \eqref{eq:loss_self}
is 0.01.

\subsubsection{Evaluation Metrics}
To evaluate the clustering performance, accuracy (ACC) and normalized mutual information (NMI) are adopted as suggested in \cite{cai2005document,xiu2025bi}. In addition, area under the curve (AUC) and the relative affinity separation score $S$ are considered to measure the relative difference between the mean intra-class and inter-class affinities \cite{schilling2021quantifying}.

\begin{table*}[t]
\centering
\caption{Ablation studies of loss functions in LRRDNN+, where the best results are marked in bold.}
\label{loss_ablation}
\renewcommand{\arraystretch}{1.2}
\setlength{\tabcolsep}{5pt}

\begin{tabular*}{\textwidth}{@{\extracolsep{\fill}}cccccccccccc@{}}
\toprule

\multirow{2}{*}{\textbf{$L_{\mathrm{reg}}$}}
& \multirow{2}{*}{\textbf{$L_{\mathrm{fun}}$}}
& \multirow{2}{*}{\textbf{Metrics}}
& \multicolumn{9}{c}{\textbf{Datasets}} \\

\cmidrule(l){4-12}

& & 
& \textbf{ORL}
& \textbf{PalmData25}
& \textbf{FRDUE}
& \textbf{USPS}
& \textbf{LUNG}
& \textbf{EYaleB}
& \textbf{AR}
& \textbf{MNIST}
& \textbf{Average} \\

\midrule

\multirow{2}{*}{$\times$}
& \multirow{2}{*}{$\times$}
& ACC
& 90.50 & 96.70 & 94.46 & 93.70
& 73.89 & 92.26 & 83.40 & 89.73
& 89.33 \\

& &
NMI
& 96.39 & 98.75 & 98.62 & 87.96
& 63.74 & 94.67 & 95.68 & 95.14
& 91.37 \\

\midrule

\multirow{2}{*}{$\times$}
& \multirow{2}{*}{$\checkmark$}
& ACC
& 93.75 & 97.65 & 94.54 & 94.15
& 81.28 & 97.86 & 86.70 & 91.05
& 92.12 \\

& &
NMI
& 96.87 & 99.20 & 98.15 & 90.72
& 61.51 & 96.29 & 96.50 & 95.79
& 91.88 \\

\midrule

\multirow{2}{*}{$\checkmark$}
& \multirow{2}{*}{$\times$}
& ACC
& 95.25 & 98.35 & 96.28 & 98.80
& 82.76 & 96.31 & 85.10 & 92.27
& 93.14 \\

& &
NMI
& 96.88 & 99.35 & 99.02 & 97.51
& 67.98 & 97.23 & 95.88 & 96.34
& 93.77 \\

\midrule

\multirow{2}{*}{$\checkmark$}
& \multirow{2}{*}{$\checkmark$}
& ACC
& \textbf{98.75}
& \textbf{99.53}
& \textbf{98.72}
& \textbf{99.40}
& \textbf{94.09}
& \textbf{99.09}
& \textbf{89.95}
& \textbf{93.43}
& \textbf{96.60} \\

& &
NMI
& \textbf{98.98}
& \textbf{99.53}
& \textbf{99.40}
& \textbf{98.60}
& \textbf{85.94}
& \textbf{98.91}
& \textbf{96.77}
& \textbf{97.27}
& \textbf{96.93} \\

\bottomrule
\end{tabular*}
\end{table*}

\begin{table*}[t]
\centering
\caption{Ablation studies of different components in LRRDNN+ on eight benchmark datasets, where the best results \\are highlighted in bold.}
\label{ablation_combined}
\footnotesize
\renewcommand{\arraystretch}{1.2}
\setlength{\tabcolsep}{3pt}

\begin{tabular*}{\textwidth}{@{\extracolsep{\fill}}lccccccccccccc@{}}
\toprule

\multirow{2}{*}{\textbf{Methods}}
& \multirow{2}{*}{\textbf{SSN}}
& \multirow{2}{*}{\textbf{Network}}
& \multirow{2}{*}{\textbf{Params}}
& \multirow{2}{*}{\textbf{Metrics}}
& \multicolumn{9}{c}{\textbf{Datasets}} \\

\cmidrule(lr){6-14}

& & & &
& \textbf{ORL}
& \textbf{\shortstack{PalmData25}}
& \textbf{FRDUE}
& \textbf{USPS}
& \textbf{LUNG}
& \textbf{EYaleB}
& \textbf{MNIST}
& \textbf{AR}
& \textbf{Average} \\

\midrule

\multirow{2}{*}{Case 1}
& \multirow{2}{*}{$\times$}
& \multirow{2}{*}{$\checkmark$}
& \multirow{2}{*}{$\checkmark$}
& ACC
& 90.50 & 94.00 & 92.60 & 97.10
& 91.63 & 98.81 & 89.65 & 82.69 & 92.12 \\

& & & & NMI
& 95.24 & 98.22 & 97.62 & 93.73
& 79.95 & 98.59 & 95.53 & 93.13 & 94.00 \\

\midrule

\multirow{2}{*}{Case 2}
& \multirow{2}{*}{$\checkmark$}
& \multirow{2}{*}{$\times$}
& \multirow{2}{*}{$\checkmark$}
& ACC
& 79.75 & 96.70 & 87.50 & 70.70
& 85.71 & 78.21 & 67.40 & 85.92 & 81.49 \\

& & & & NMI
& 87.28 & 98.52 & 94.61 & 68.64
& 63.81 & 84.52 & 80.61 & 91.37 & 83.67 \\

\midrule

\multirow{2}{*}{Case 3}
& \multirow{2}{*}{$\checkmark$}
& \multirow{2}{*}{$\checkmark$}
& \multirow{2}{*}{$\times$}
& ACC
& 94.25 & 98.10 & 96.32 & 98.30
& 77.83 & 97.38 & 90.61 & 86.57 & 92.42 \\

& & & & NMI
& 95.69 & 98.31 & 98.97 & 96.81
& 72.31 & 97.29 & 96.11 & 96.21 & 93.96 \\

\midrule

\multirow{2}{*}{\textbf{Case 4}}
& \multirow{2}{*}{$\checkmark$}
& \multirow{2}{*}{$\checkmark$}
& \multirow{2}{*}{$\checkmark$}
& ACC
& \textbf{98.75}
& \textbf{99.35}
& \textbf{98.72}
& \textbf{99.40}
& \textbf{94.09}
& \textbf{99.09}
& \textbf{93.43}
& \textbf{89.95}
& \textbf{96.60} \\

& & & & NMI
& \textbf{98.98}
& \textbf{99.53}
& \textbf{99.40}
& \textbf{98.60}
& \textbf{85.94}
& \textbf{98.91}
& \textbf{97.27}
& \textbf{96.77}
& \textbf{96.93} \\

\bottomrule
\end{tabular*}
\end{table*}

\begin{figure*}[t]
    \centering

    {\footnotesize
    \setlength{\tabcolsep}{3pt}
    \renewcommand{\arraystretch}{1.1}

    \begin{tabular}{@{}lll@{}}
    \mbox{\textcolor[HTML]{8C564B}{\rule[0.55ex]{1.8em}{1.1pt}}\hspace{0.3em}ETLRR}  \hspace{0.3em}
    \mbox{\textcolor[HTML]{9467BD}{\rule[0.55ex]{1.8em}{1.1pt}}\hspace{0.3em}JSSC}  \hspace{0.3em}
    \mbox{\textcolor[HTML]{2CA02C}{\rule[0.55ex]{1.8em}{1.1pt}}\hspace{0.3em}PRO-DSC}  \hspace{0.3em}
    \mbox{\textcolor[HTML]{1F77B4}{\rule[0.55ex]{1.8em}{1.1pt}}\hspace{0.3em}LIHFSS-DSC}  \hspace{0.3em}
    \mbox{\textcolor[HTML]{FF7F0E}{\rule[0.55ex]{1.8em}{1.1pt}}\hspace{0.3em}LRRDNN}  \hspace{0.3em}
    \mbox{\textcolor[HTML]{D62728}{\rule[0.55ex]{1.8em}{1.1pt}}\hspace{0.3em}LRRDNN+} \\

    \end{tabular}
    \par
    }

    \vspace{0mm}

    \subfigcapskip=-1pt

    \subfigure[ORL]{%
        \label{a}
        \includegraphics[width=4.3cm]{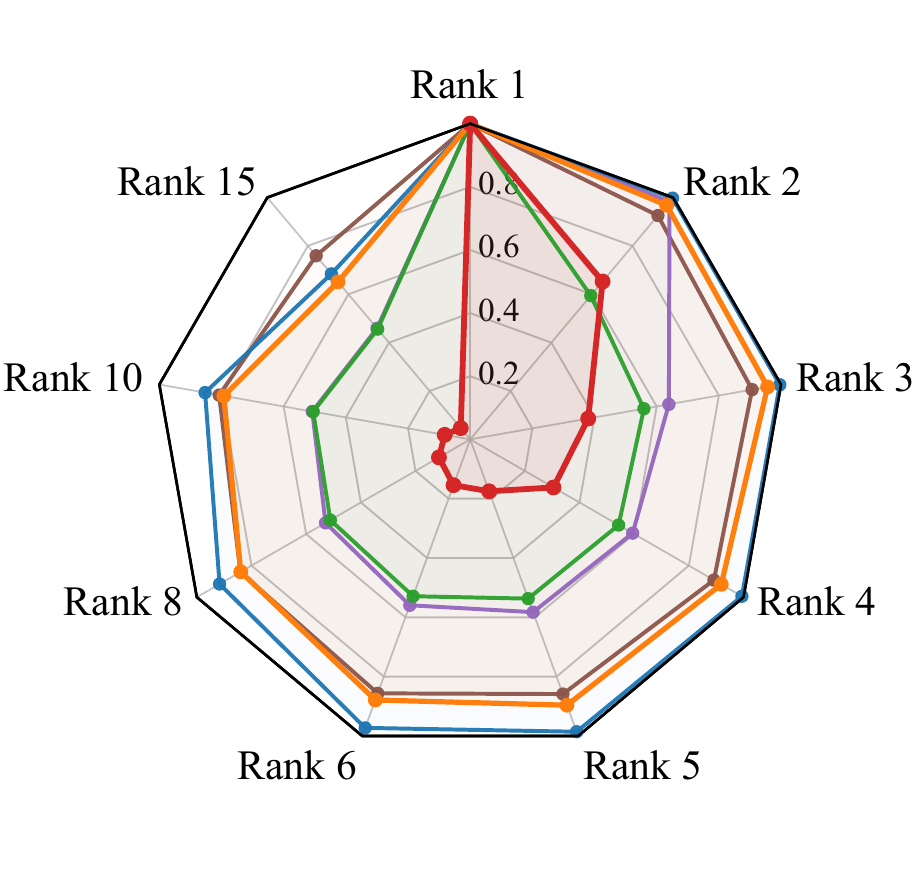}%
    }\hfill
    \subfigure[PalmData25]{%
        \label{b}
        \includegraphics[width=4.3cm]{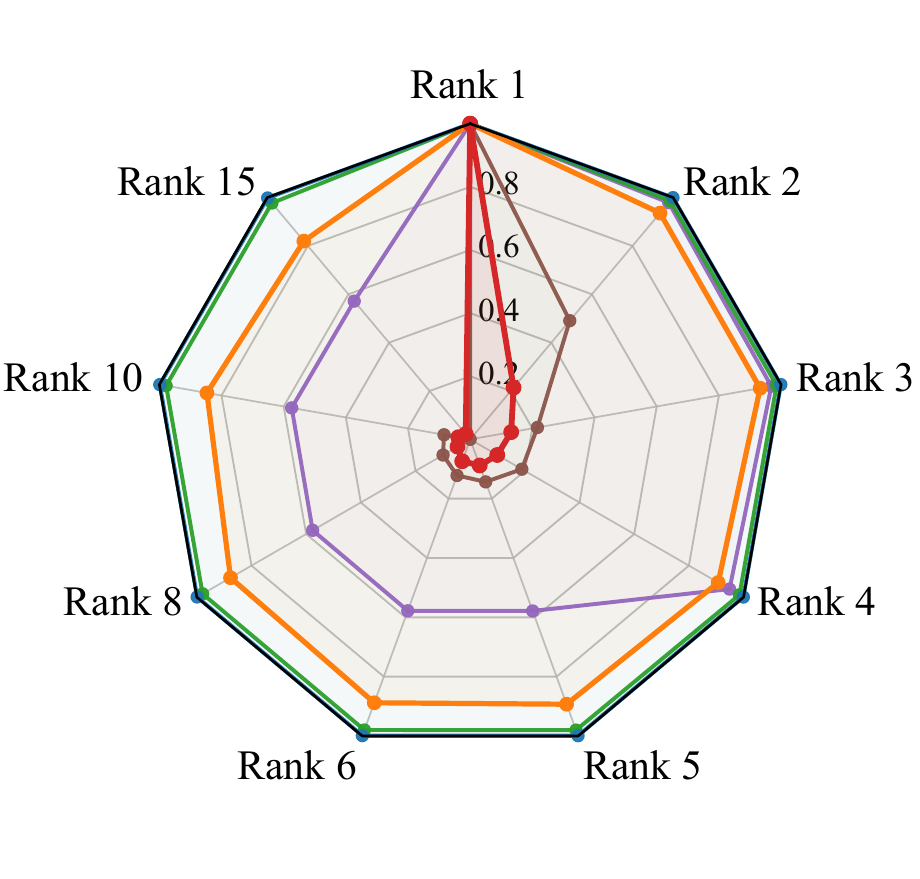}%
    }\hfill
    \subfigure[FRDUE]{%
        \label{c}
        \includegraphics[width=4.3cm]{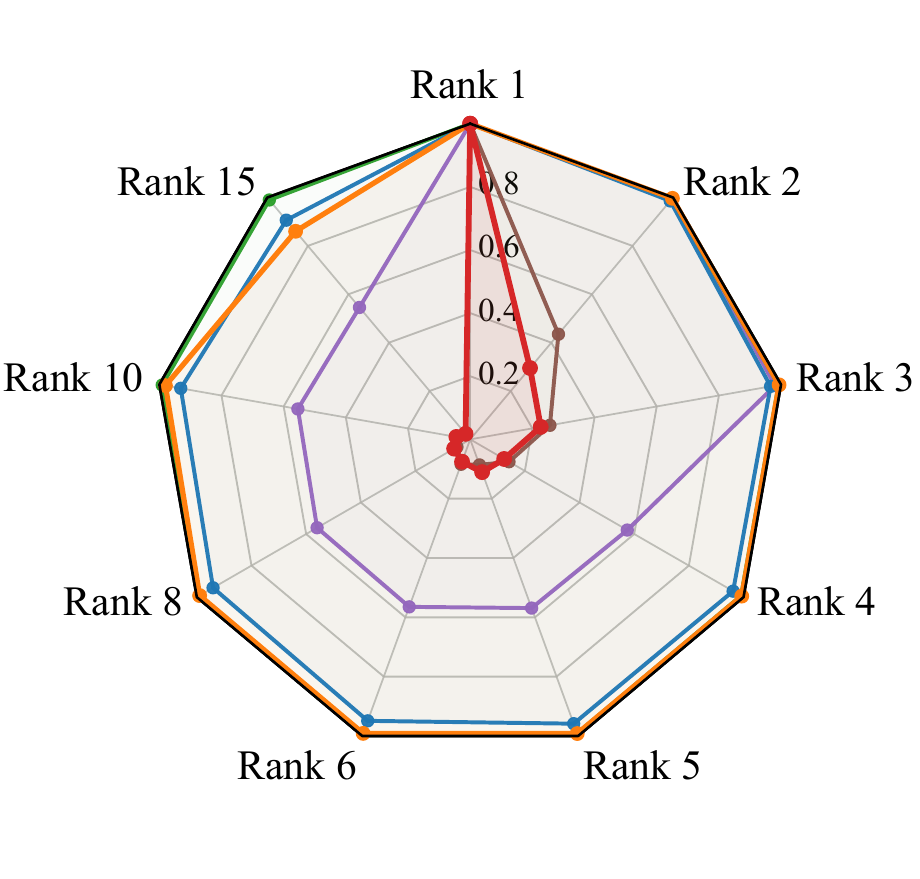}%
    }\hfill%
    \subfigure[USPS]{%
        \label{d}
        \includegraphics[width=4.3cm]{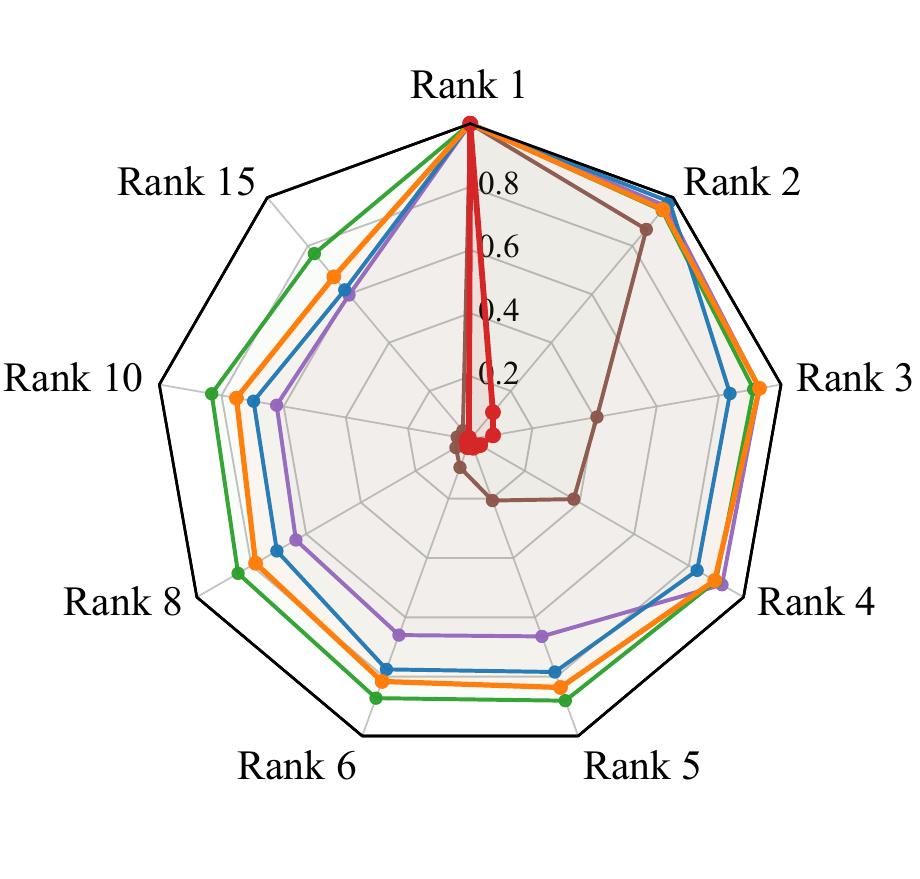}%
    }%

    \par\vspace{0mm}

    \subfigure[LUNG]{%
        \label{e}
        \includegraphics[width=4.3cm]{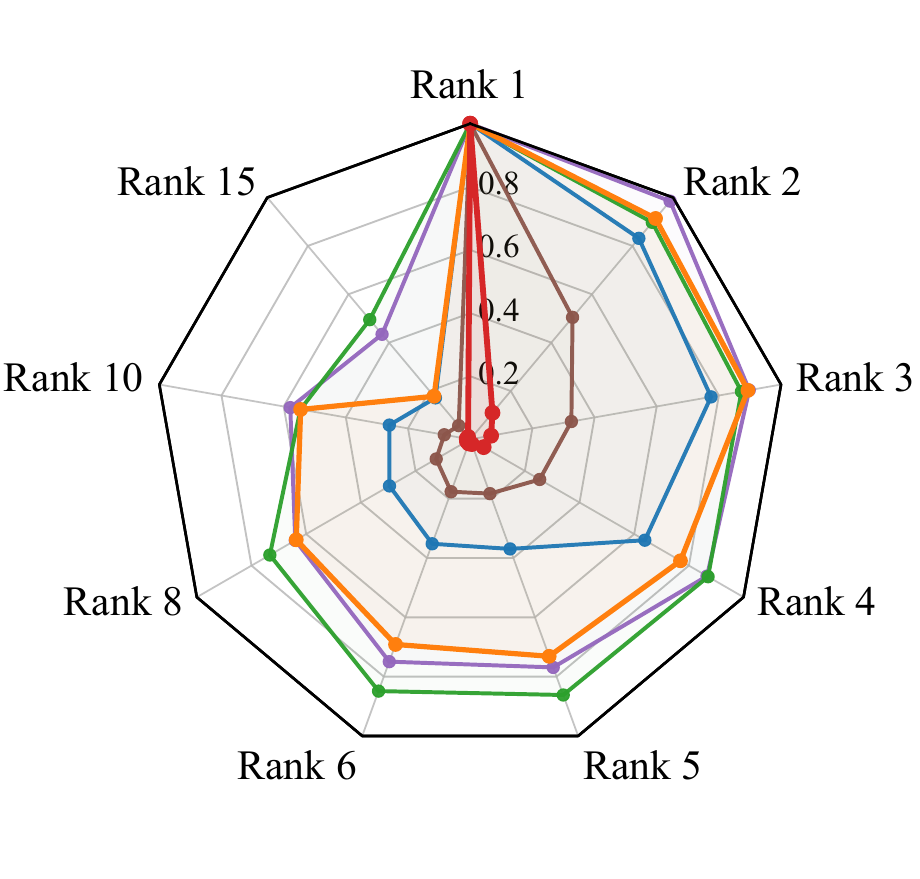}%
    }\hfill%
    \subfigure[EYaleB]{%
        \label{f}
        \includegraphics[width=4.3cm]{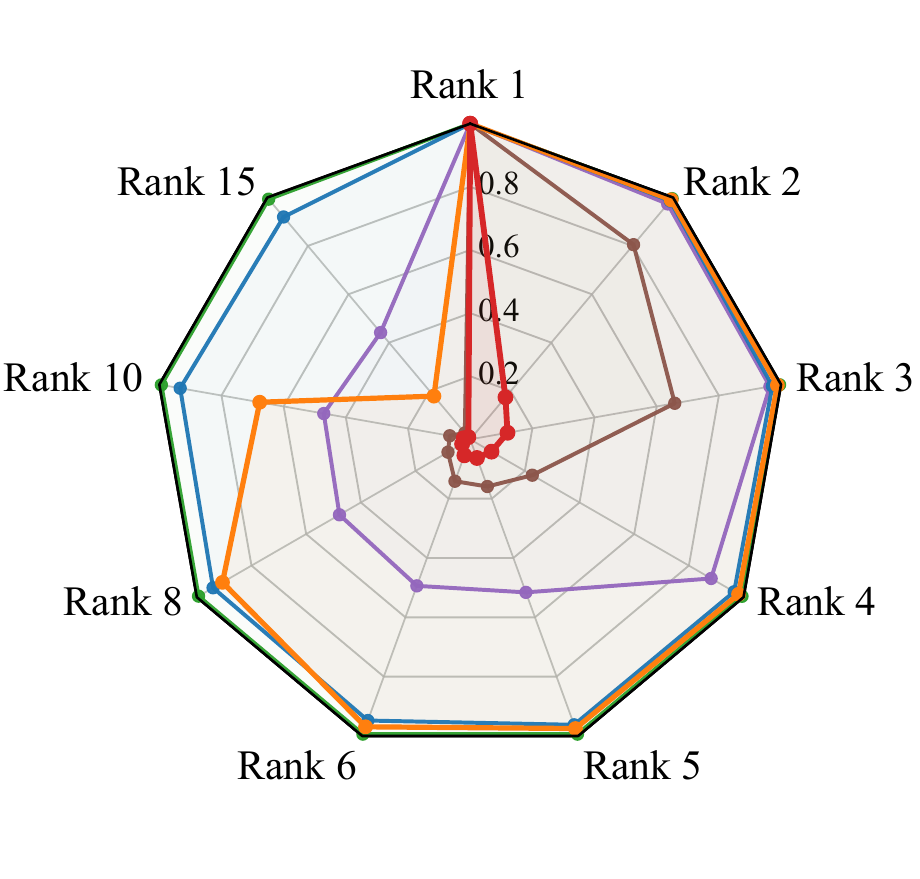}%
    }\hfill%
    \subfigure[MNIST]{%
        \label{g}
        \includegraphics[width=4.3cm]{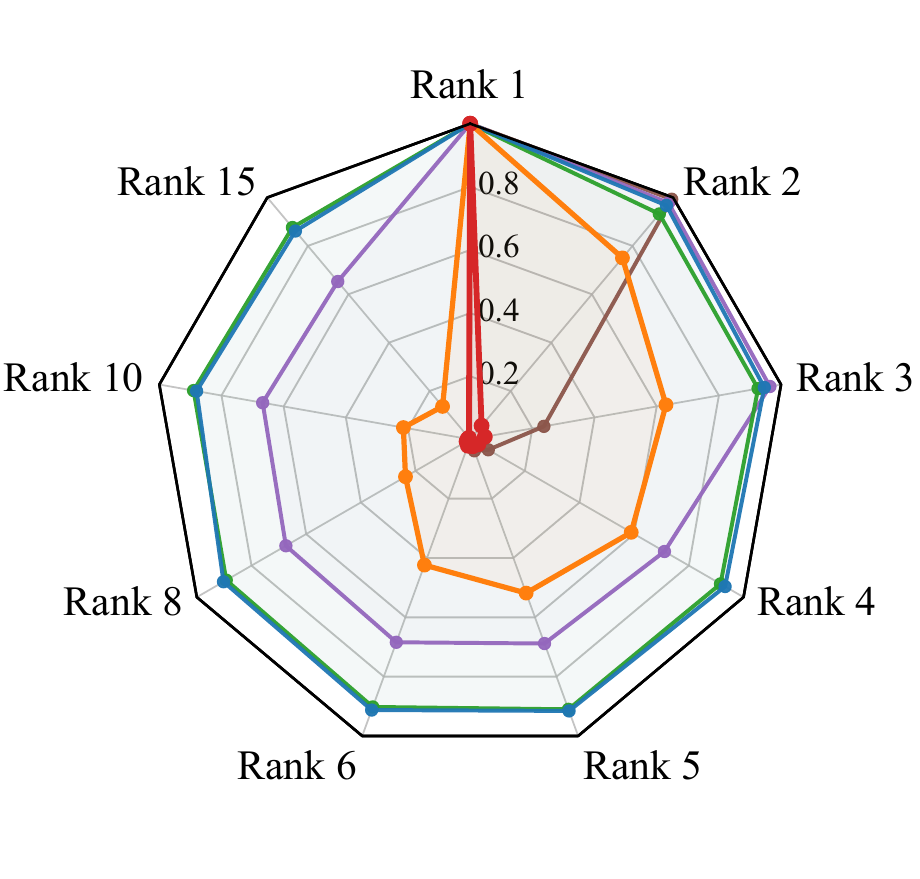}%
    }\hfill%
    \subfigure[AR]{%
        \label{h}
        \includegraphics[width=4.3cm]{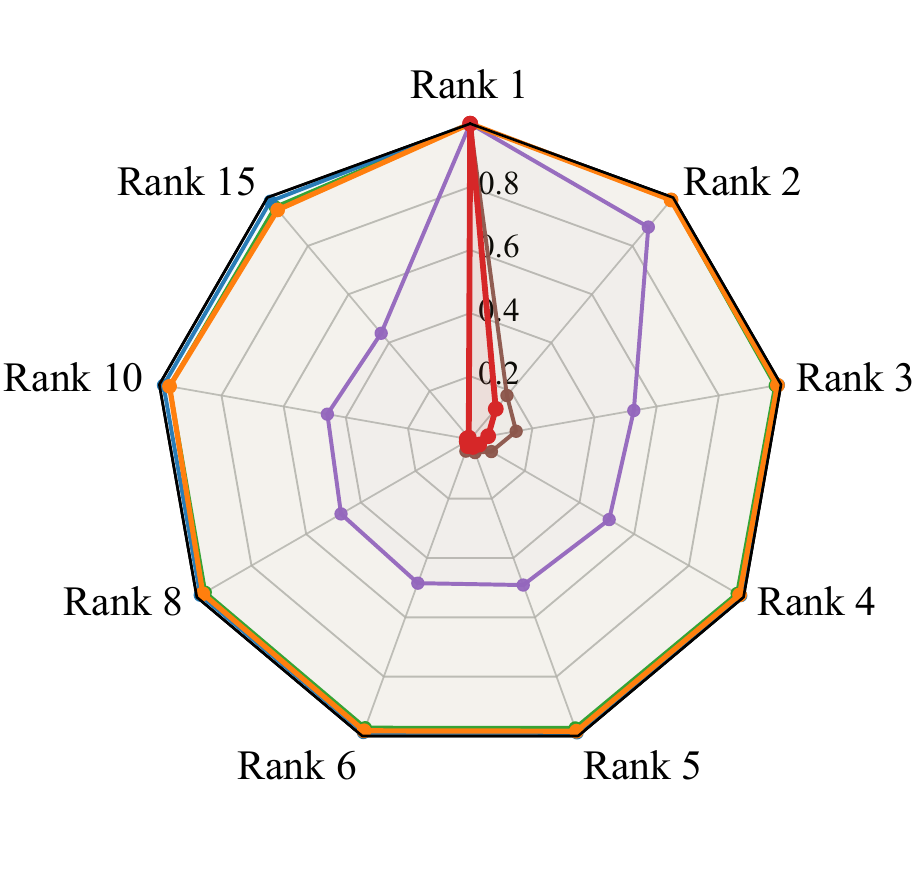}%
    }%

    \vspace{-1mm}
    \caption{Comparison of normalized singular-value spectra
    of different methods across eight benchmark datasets.}
    \label{rank_radar_8datasets}

\end{figure*}

\begin{figure*}[!h]
    \centering
    \subfigcapskip=-1pt
    \subfigure[ORL]{
        \label{a}
        \centering
        \includegraphics[width=4.3cm]{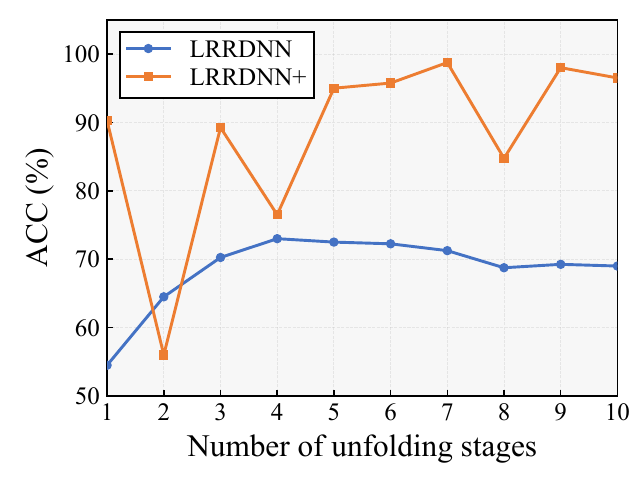}
    }\hspace{-2mm}
    \subfigcapskip=-1pt
    \subfigure[PalmData25]{
        \label{b}
        \centering
        \includegraphics[width=4.3cm]{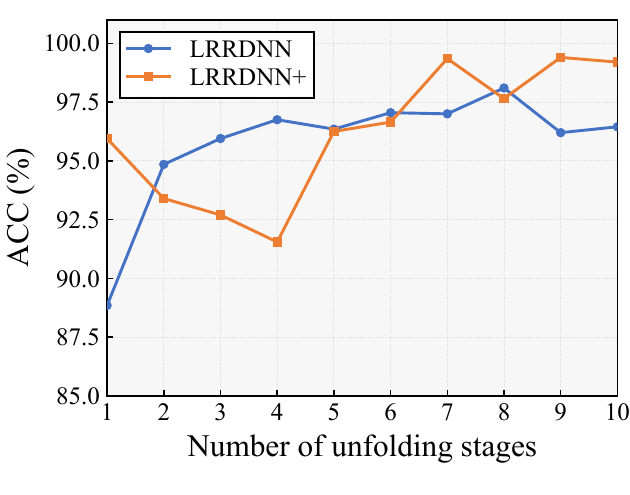}
    }\hspace{-2mm}
    \subfigcapskip=-1pt
    \subfigure[FRDUE]{
        \label{c}
        \centering
        \includegraphics[width=4.3cm]{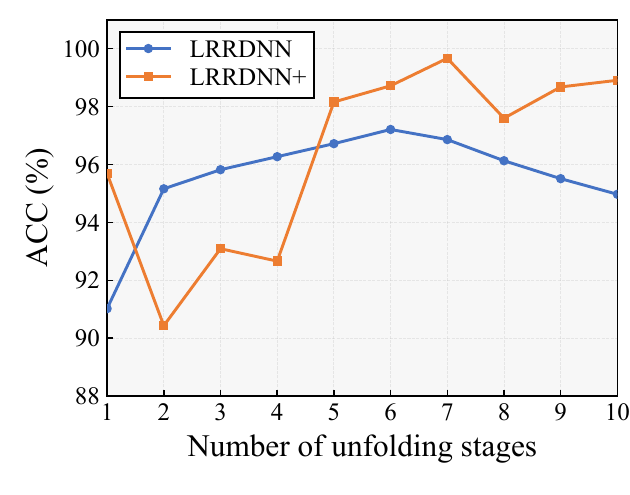}
    }\hspace{-2mm}
    \subfigcapskip=-1pt
    \subfigure[USPS]{
        \label{d}
        \centering
        \includegraphics[width=4.3cm]{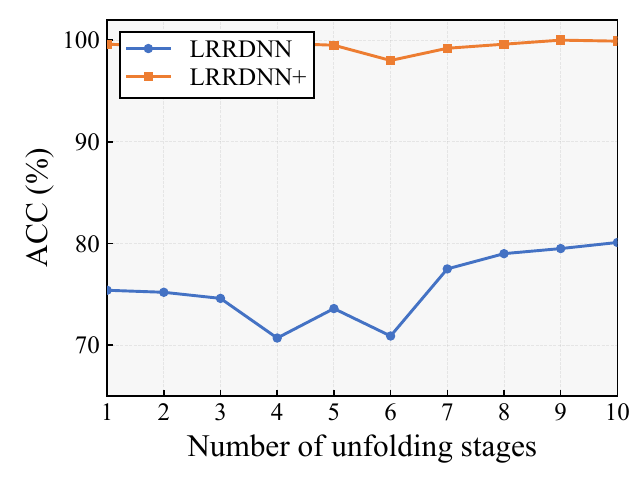}
    }\hspace{-2mm}

    \subfigure[LUNG]{
        \label{e}
        \centering
        \includegraphics[width=4.3cm]{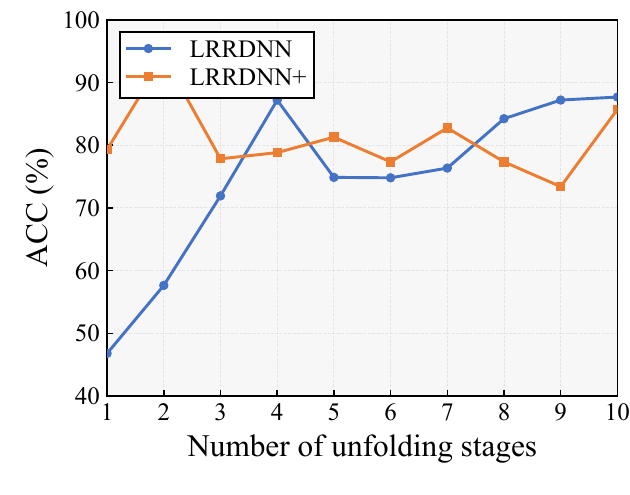}
    }\hspace{-2mm}
    \subfigcapskip=-1pt
    \subfigure[EYaleB]{
        \label{f}
        \centering
        \includegraphics[width=4.3cm]{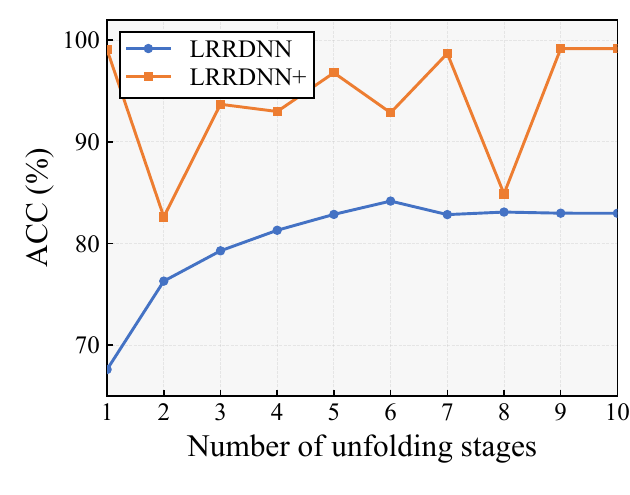}
    }\hspace{-2mm}
    \subfigcapskip=-1pt
    \subfigure[MNIST]{
        \label{g}
        \centering
        \includegraphics[width=4.3cm]{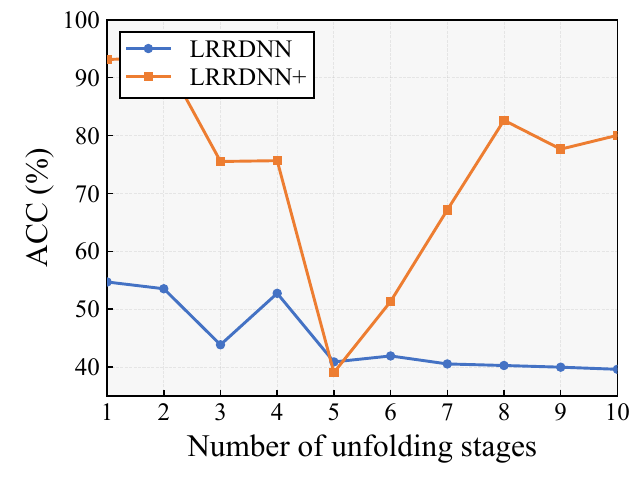}
    }\hspace{-2mm}
    \subfigcapskip=-1pt
    \subfigure[AR]{
        \label{h}
        \centering
        \includegraphics[width=4.3cm]{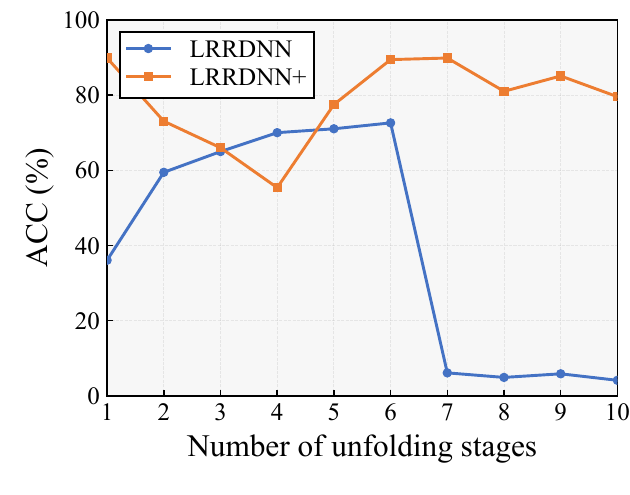}
    }\hspace{-2mm}
    \vspace{-0.1cm}
\caption{Effect of the number of unfolding stages $K$ on the clustering
    performance of LRRDNN across eight benchmark datasets. } \label{plot-stage}
\end{figure*}

\begin{figure*}[t]
    \centering
    \subfigcapskip=-1pt
    \subfigure[ORL]{
        \label{a}
        \centering
        \includegraphics[width=4.3cm]{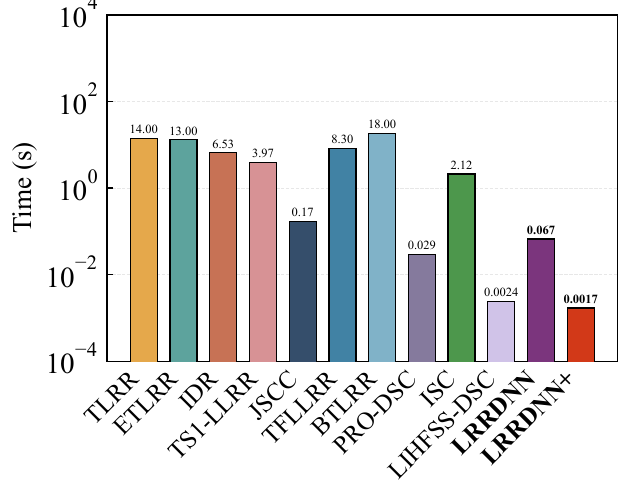}
    }\hspace{-2mm}
    \subfigcapskip=-1pt
    \subfigure[PalmData25]{
        \label{b}
        \centering
        \includegraphics[width=4.3cm]{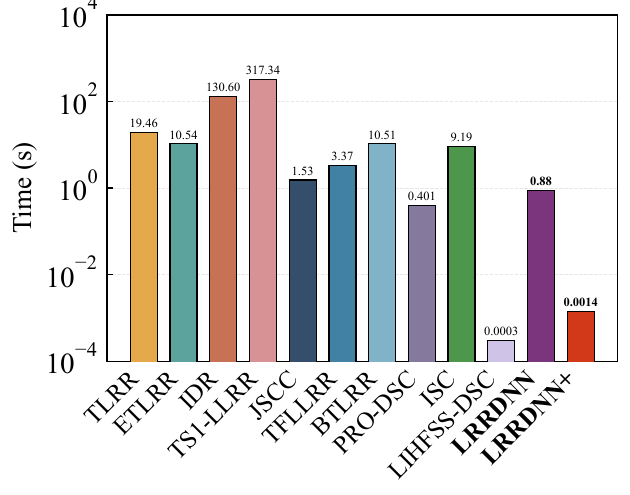}
    }\hspace{-2mm}
    \subfigcapskip=-1pt
    \subfigure[FRDUE]{
        \label{c}
        \centering
        \includegraphics[width=4.3cm]{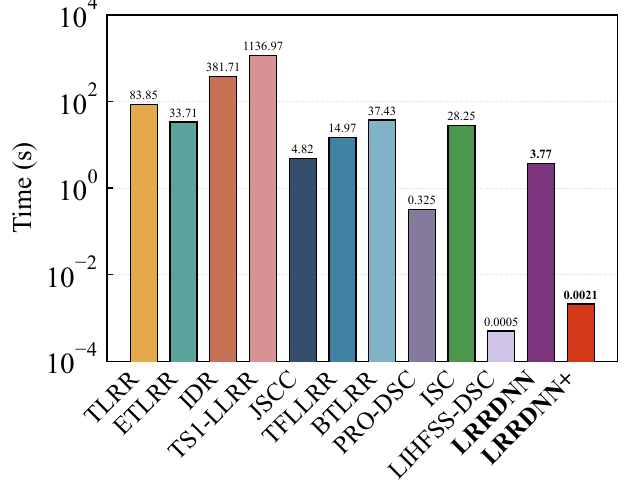}
    }\hspace{-2mm}
    \subfigcapskip=-1pt
    \subfigure[USPS]{
        \label{d}
        \centering
        \includegraphics[width=4.3cm]{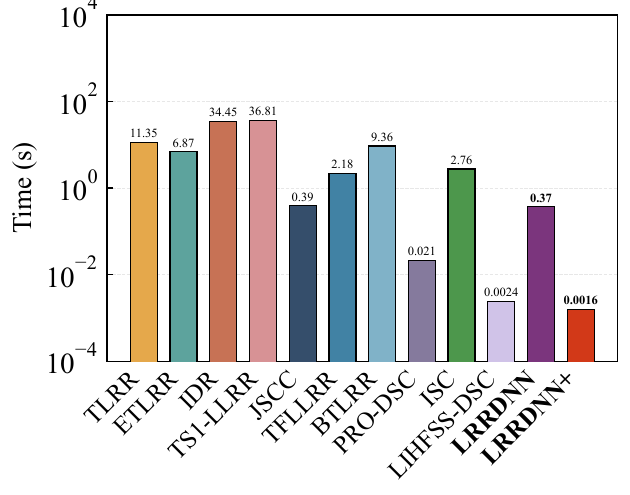}
    }\hspace{-2mm}

    \subfigure[LUNG]{
        \label{e}
        \centering
        \includegraphics[width=4.3cm]{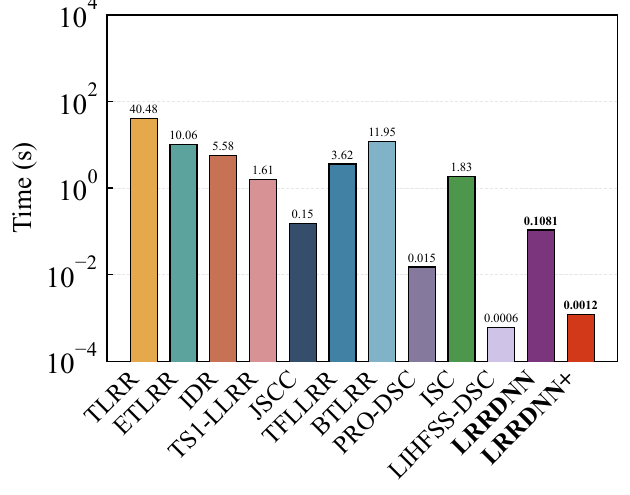}
    }\hspace{-2mm}
    \subfigcapskip=-1pt
    \subfigure[EYaleB]{
        \label{f}
        \centering
        \includegraphics[width=4.3cm]{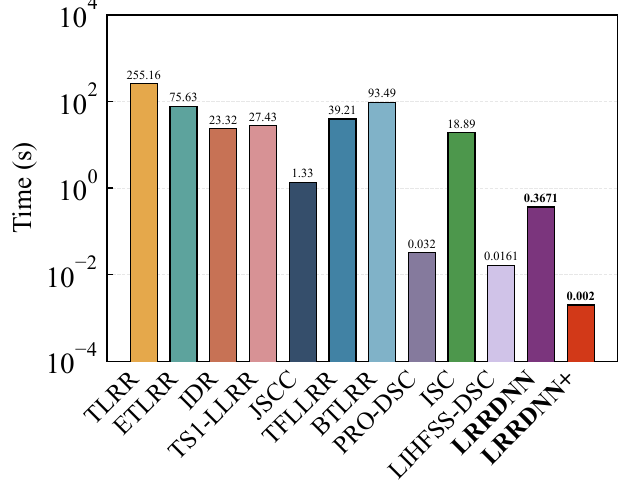}
    }\hspace{-2mm}
    \subfigcapskip=-1pt
    \subfigure[MNIST]{
        \label{g}
        \centering
        \includegraphics[width=4.3cm]{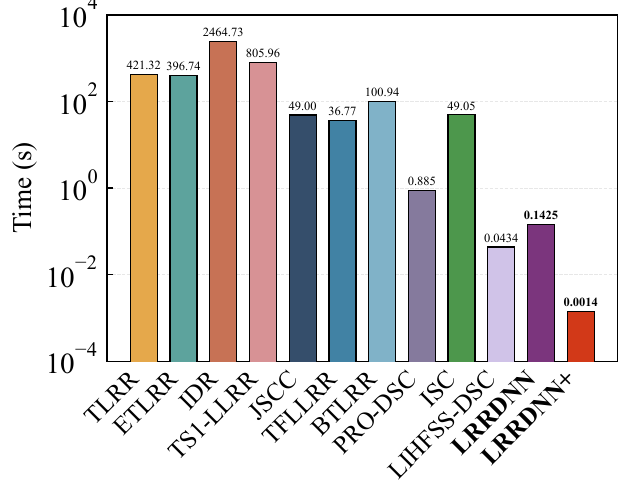}
    }\hspace{-2mm}
    \subfigcapskip=-1pt
    \subfigure[AR]{
        \label{h}
        \centering
        \includegraphics[width=4.3cm]{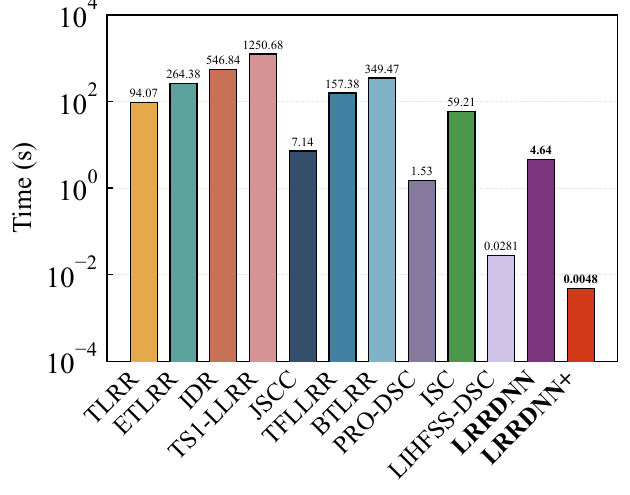}
    }\hspace{-2mm}
    \vspace{-0.1cm}
\caption{Computational efficiency of different methods 
across eight benchmark datasets, where the running time is displayed on  a logarithmic scale.} \label{plot-time}
\end{figure*}

\begin{figure}[!t]
    \centering
    \includegraphics[width=0.90\linewidth]
    {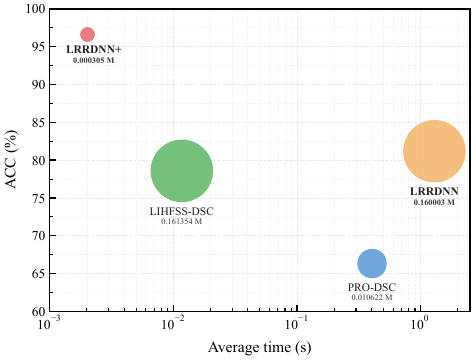}
    \caption{Comparison of model parameters, average time, and clustering performance of deep learning methods.}
    \label{fig:parameter_acc}
\end{figure}

\subsection{Clustering Results}\label{Clustering Results}

Table \ref{tab:acc} reports the clustering performance of different methods in terms of ACC, where he best results are highlighted in bold. It can be observed that LRRDNN achieves an average ACC of 81.18\%, outperforming the state-of-the-art IDR and LIHFSS-DSC. This indicates that the introduction of the SSN enables a refined processing of the self-representation matrix. Furthermore, LRRDNN+ boosts the average ACC to 96.60\%, achieving the best performance across all eight datasets. In essence, this method replaces predefined proximal mappings and iterative Newton-direction computations with learnable convolutional modules, thereby establishing a more flexible update mechanism that allows the network to better adapt to diverse data characteristics. In addition, Table \ref{tab:nmi} presents the corresponding NMI results, which are similar to the ACC results. Notably, on the MNIST dataset, the NMI for LRRDNN+ reaches as high as 97.27\%, whereas other comparative methods generally yield values below 50\%. This further demonstrates the effectiveness of the proposed method for large-scale datasets.

Fig. \ref{ROBUST_ACC} and Fig. \ref{ROBUST_NMI} evaluate the robustness of the compared methods under noise ratios ranging from 0\% to 35\%. It can be observed that LRRDNN+ generally maintains higher ACC and NMI curves than the competing methods across most datasets, with LRRDNN also demonstrating strong competitiveness. In particular, on the USPS dataset with 35\% noise, LRRDNN+ achieves an ACC of 98.84\% and an NMI of 98.89\%, significantly outperforming other comparative methods. It should be noted that, on the LUNG dataset, the NMI results for LRRDNN+ actually improve as the noise level increases. This robustness can be attributed to the adaptive learning of low-rank self-representation and sparse errors.

Furthermore, Fig. \ref{fig:affinity_distribution} visualizes the intra-class and inter-class affinity distributions learned by different methods on the ORL dataset. The results reveal considerable differences in the separation between the two distributions. Among the compared methods, LRRDNN+ achieves a relatively high AUC of 0.973, outperforming LRRDNN by 0.054. This indicates that, in 97.3\% of randomly selected intra-class and inter-class pairwise comparisons, the intra-class pair receives a higher affinity score than the inter-class pair, with ties counted as half. Although IDR obtains the highest S score of 0.941, its AUC is only 0.878, indicating that a larger difference in mean affinities does not necessarily translate into better overall pairwise discrimination.

\subsection{Ablation Experiments}\label{Ablation Experiments}
To investigate the contributions of different components in the proposed LRRDNN+, we first examine the impact of the graph-based regularization loss $L_{\textrm{reg}}$ and the functional consistency loss  $L_{\textrm{fun}}$. As shown in Table \ref{loss_ablation}, incorporating either of these loss functions improves clustering performance compared to a configuration without such additional constraints. Here, the graph-based regularization loss preserves the structural relationships among samples by encouraging representations of highly correlated samples to remain similar. The function-consistency loss constrains the intermediate representations at each unfolding stage to satisfy the underlying SSN optimality conditions. These two losses play different roles in network training, with the former enhancing the structural discrimination of learned representations and the latter maintaining consistency with the underlying optimization. 

Next, we examine the following four configurations
\begin{itemize}
    \item \textbf{Case 1:} The SSN module is removed and replaced with first-order methods.
    \item \textbf{Case 2:} The learnable convolutional modules are removed and replaced with fully connected networks.
    \item \textbf{Case 3:} Parameters are shared across all unfolding stages, rather than being learned independently.
    \item \textbf{Case 4:}  Our complete LRRDNN+.
\end{itemize}
As shown in Table \ref{ablation_combined}, in Case 1, the average ACC and NMI drop to 92.12\% and 94.00\%, respectively. This indicates that the SSN module incorporates generalized second-order information into the optimization process of the self-representation matrix, providing a curvature-aware update mechanism that refines the representation coefficients at each unfolding stage. In Case 2, removing the learnable convolutional module leads to a more significant performance decline, with the average ACC and NMI falling to 81.49\% and 83.67\%, respectively. This demonstrates that the lightweight convolutional solver effectively learns to update the representation based on optimization residuals, thereby enhancing the representation capability. In Case 3, sharing parameters across all unfolding stages also results in a drop in performance. Therefore, distinct parameter configurations are required for each stage to accommodate its specific update characteristics.

In summary, these ablation experiments validate the roles of the individual modules in the proposed method.

\subsection{Discussions}\label{Discussions}
This section presents a further analysis from four aspects, including low-rank properties, unfolding sensitivity, computational efficiency, and statistical analysis.

\subsubsection{Low-rank Properties}
The normalized singular-value spectra of the selected six methods are compared across eight benchmark datasets, as shown in Fig. \ref{rank_radar_8datasets}. It can be found that LRRDNN+ exhibits a more pronounced singular-value decay than the competing methods across all datasets, with most singular values beyond the leading component remaining close to zero. Although LRRDNN also captures low-rank structures through nuclear norm regularization, its singular-value spectra generally decay more gradually than those of LRRDNN+. This indicates that LRRDNN+ produces more compact representations by concentrating the dominant information in fewer singular components. 

\subsubsection{Unfolding Sensitivity}
Different numbers of unfolding stages are compared, and the results are shown in Fig. \ref{plot-stage}. As the number of unfolding stages increases, the clustering performance exhibits different trends across datasets, reflecting variations in data characteristics and underlying subspace structures. Therefore, the unfolding depth of LRRDNN is selected individually for each dataset according to its clustering performance. For LRRDNN+, each additional unfolding stage introduces extra learnable convolutional transformations and representation updates, increasing the computational cost and model complexity. Considering the trade-off between clustering performance and computational efficiency,  LRRDNN+ adopts a single unfolding stage with $K=1$.

\begin{figure}[t]
        \centering
        \includegraphics[width=\linewidth]     {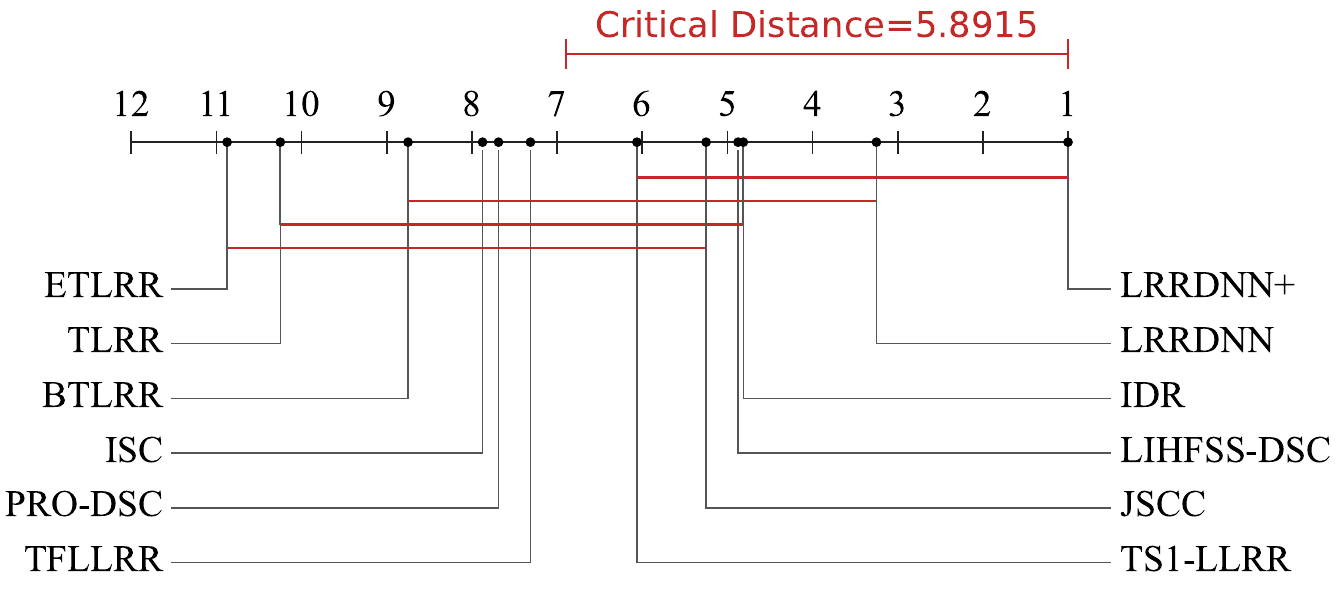}
            \vspace{-0.6cm}
        \captionof{figure}{Post-hoc Nemenyi test in terms of ACC.}
        \label{fig:ACC_nemenyi}
\end{figure}

\subsubsection{Computational Efficiency}

As shown in Fig. \ref{plot-time}, obvious differences in running time can be observed among the compared methods across the eight datasets. It is worth noting that the competing methods are executed on CPU, except for PRO-DSC, LIHFSS-DSC, LRRDNN, and LRRDNN+, which are implemented on GPU. Under these execution settings, LIHFSS-DSC and LRRDNN+ exhibit particularly short running times across the datasets. Furthermore, Fig. \ref{fig:parameter_acc} presents a comparative analysis of model complexity and average clustering performance for deep learning methods. It is found that LRRDNN+ achieves the highest ACC with only 0.000305 M parameters, approximately 500 times fewer than LIHFSS-DSC. These results demonstrate the favorable computational efficiency and lightweight update architecture of our methods.

\subsubsection{Statistical Analysis}

Fig. \ref{fig:ACC_nemenyi}  shows the statistical differences  using the post-hoc Nemenyi test with the critical difference criterion in terms of ACC. The results reveal statistically significant differences between methods with substantially different average ranks, particularly between the top-ranked methods and ETLRR. By contrast, no significant differences are observed between LRRDNN+ and LRRDNN, IDC or LIHFSS-DSC. Notably, our LRRDNN+ achieves the best average rank, indicating its consistently competitive clustering performance across the benchmark datasets.

\section{Conclusion}\label{Conclusion}
This paper presents two deep unfolding methods for subspace clustering called LRRDNN and LRRDNN+. Unlike the existing LRR solvers, LRRDNN unfolds the SSN-based iterative optimization procedure into a stage-wise trainable network, where the proximal mappings characterize the low-rank and sparse components and
the semismooth Newton update refines the self-representation matrix using generalized second-order information. Meanwhile, the regularization,
penalty, and step-size parameters are learned during training, reducing the dependence on manual parameter selection. Moreover, LRRDNN+ further generalizes the regularization terms and replaces the predefined
proximal mappings and iterative Newton-direction computation with lightweight learnable modules. In this way, these two methods retain the optimization structure of LRR while improving the flexibility of the
unfolding process. Experimental results on eight popular datasets
demonstrate the effectiveness of our LRRDNN and LRRDNN+, while the ablation studies further verify the contribution of
the SSN-based unfolding mechanism.

Future work will explore adaptive unfolding stages and parameter-sharing strategies to further reduce the computational cost. In addition, extending the current framework to more complex data structures, such as multi-view and nonlinear subspace data, is also of significant importance.

\bibliographystyle{IEEEtran}
\bibliography{mybib}

\end{document}